\pdfoutput=1
\documentclass[10pt]{article}
\usepackage{coolnexttr}
\shorttitle{RSIGames-Play: Receipt-Grounded Cross-Episode Game Learning}
\graphicspath{{figs/}}

\reporttitle{RSIGames-Play: A Receipt-Grounded Framework for\\ Cross-Episode Game Learning, Execution Contracts,\\ and Reproducibility Boundaries}
\reportauthors{Lin Wang\textsuperscript{1,$\ast$}, YiJun Jiang\textsuperscript{1,$\ast$}, JunYe Chen\textsuperscript{1,$\ast$}, Yan Mo\textsuperscript{2},\\ YeYu Su\textsuperscript{3}, Shuaiqi Cheng\textsuperscript{4}, Zhidian Yuan\textsuperscript{5}, ChiHeng Xu\textsuperscript{1,$\dagger$}}
\reportauthornote{\textsuperscript{1}Coolnext \quad \textsuperscript{2}Stevens Institute of Technology \quad \textsuperscript{3}Peking University\\ \textsuperscript{4}The Hong Kong University of Science and Technology (Guangzhou) \quad \textsuperscript{5}Tsinghua University\\[2pt] {\footnotesize$^{\ast}$Equal contribution. \quad $^{\dagger}$Corresponding author.}}
\reportpartners{affiliation-logos}
\hypersetup{pdfauthor={Lin Wang, YiJun Jiang, JunYe Chen, Yan Mo, YeYu Su, Shuaiqi Cheng, Zhidian Yuan, ChiHeng Xu}}
\reportlinks{\href{https://github.com/Coolnextai/RSIGames-Play/tree/100e0b99ece64b7daf2cd39513a0b04aa289bbc8}{Code (commit \texttt{100e0b9})} \quad{\color{cngray}$\cdot$}\quad \href{https://github.com/Coolnextai/RSIGames-PlayBench}{Benchmark} \quad{\color{cngray}$\cdot$}\quad \href{https://coolnext.ai/?view=play&lang=en}{Project Page} \quad{\color{cngray}$\cdot$}\quad \href{https://coolnext.ai/contact/}{Contact}}
\reportdate{December 2026}

\begin{document}
\maketitlepage

\begin{abstract}
A language-model agent that plays a real-time game can make two kinds of mistakes. It can choose a bad action, or it can believe that an action happened when the game actually did something else. Cross-episode learning makes the second kind worse, because a rule distilled from misattributed outcomes carries the error into every later episode. We present RSIGames-Play, an open-source framework that connects games through two-function adapters, grounds every action claim in a receipt from the game, and learns rules across episodes only from receipt-backed, paired evidence. Its \emph{receipt-grounded execution} (RGE) contract stamps each snapshot with a session, a revision, and an expiry, re-checks each intent at the execution boundary, persists it before dispatch, releases it only on a matching terminal receipt, and keeps ambiguous outcomes as \emph{unknown}. A learning interface accepts a proposal only if it cites completed receipts and pre-declares a two-arm comparison, and it returns \emph{supported}, \emph{refuted}, or \emph{unknown}. We examine the evidence at a pinned commit. In the real-time boss game CAIRNFALL, a learner starting from empty knowledge wrote a 17-rule controller that won 28 of 30 sealed-seed games (Wilson 95\% interval $[0.79, 0.98]$), and all three SHA-256 commitments match. An archive of 62 episodes (1,050 native steps) replays exactly. A receipt-derived rule predicts lava deaths on 53 unseen seeds with no false positives, but its first paired test in play stays at ceiling, because the adapter already gives the agent the same information. After the pinned commit, GPT-6.2 Sol played 15.16 hours of GTA VI story mode through the same contract without human intervention, reported here as an unranked showcase. We grade every claim by reproducibility level, from artifact hashes through native replay to live re-execution.
\end{abstract}

\etocdepthtag.toc{cnmain}
\section{Introduction}
\label{sec:intro}

Language-model agents now play games designed for human players, including Minecraft through code-writing skill libraries~\citep{voyager,jarvis1}, commercial titles through screenshots and keyboard events~\citep{cradle,sima}, and full-length AAA games in real time~\citep{lumine2,gamer}. Benchmarks measure how well frontier models play~\citep{balrog,lmgame,videogamebench,orak,realtimebench}, and a parallel literature lets agents improve across episodes without weight updates by storing reflections, insights, skills, or evolving playbooks~\citep{reflexion,expel,clin,awm,dynamiccheatsheet,ace}. The longer-term goal of \emph{recursive} self-improvement, in which a system improves the procedure by which it improves, is again an active research direction~\citep{stop,adas,dgm,alphaevolve}.

\begin{figure}[!t]
\centering
\includegraphics[width=0.97\textwidth]{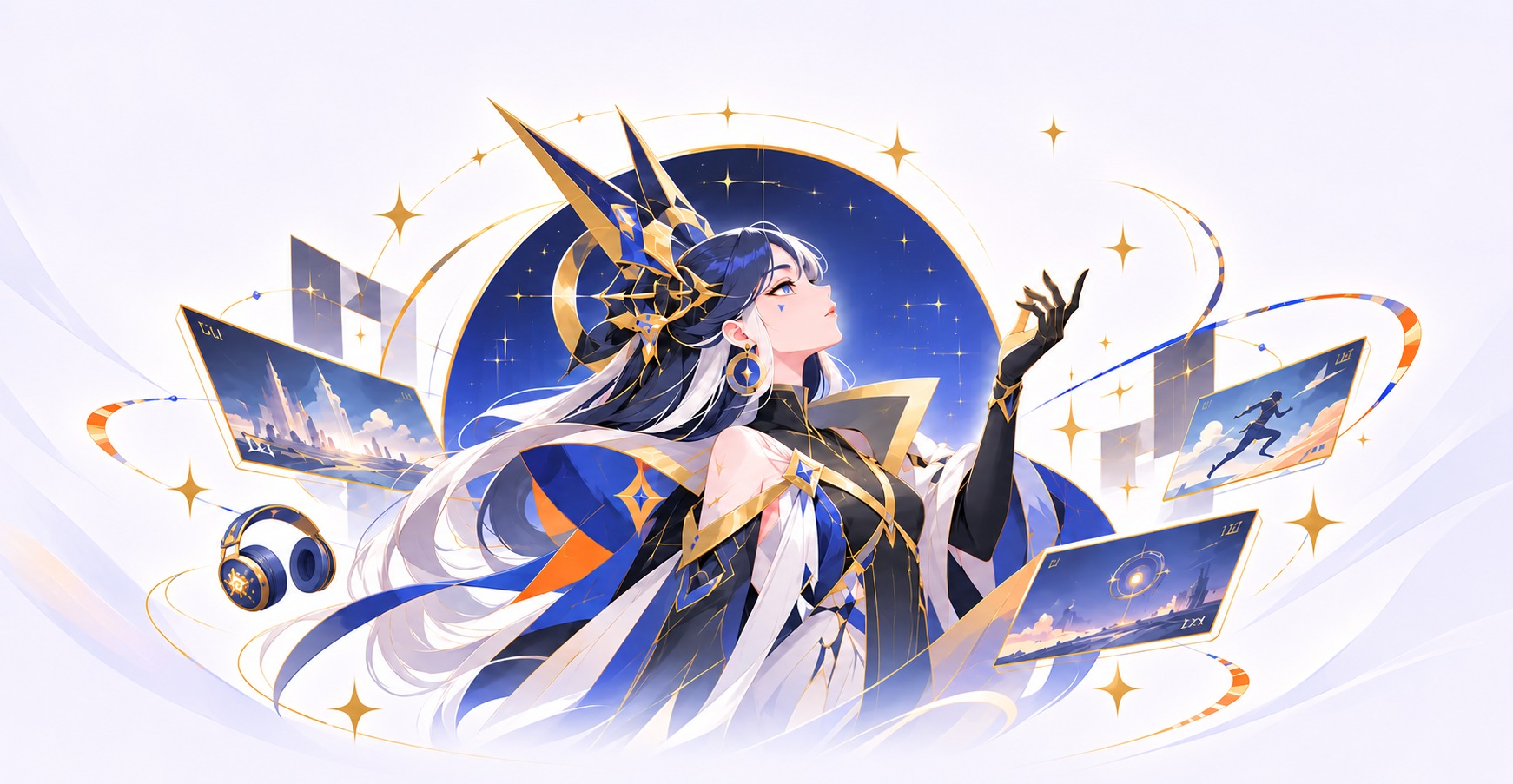}\par\vspace{8pt}
\resizebox{0.97\textwidth}{!}{\input{fig-teaser.tex}}
\caption{\textbf{RSIGames-Play at a glance.} A game joins the framework through an adapter with two functions. \code{observe} returns a versioned snapshot of what a player could know, and \code{act} re-checks an intent at the execution boundary and returns a receipt from the game. The \emph{gameplay layer} turns model decisions into persisted, deduplicated intents and accepts an effect only on a matching terminal receipt. The \emph{learning layer} reads only observations and receipts, accepts a proposed rule only with receipt-backed, pre-declared paired evidence, and freezes versioned rules that guide the same model in later episodes without weight updates. The numbers at the bottom summarize the evidence examined in this report. The illustration at the top is the project's key visual and contains no data.}
\label{fig:teaser}
\end{figure}

Most of this work implicitly assumes that the agent knows what its actions \emph{did}. In turn-based text environments the assumption is harmless, because the environment returns the next observation synchronously. In a real-time game it breaks in three ways.
\textbf{(i) Staleness.} By the time a model has read a snapshot and chosen an action, the world has moved on. The action may no longer be legal, sensible, or even refer to the same object~\citep{realtimebench}.
\textbf{(ii) Ambiguous execution.} A tool call that returns ``OK'' may mean the input was queued, started, or finished, and a crash or timeout between dispatch and confirmation leaves the outcome unknown, the classic problem of remote procedure call semantics~\citep{rpc,helland2012}.
\textbf{(iii) Misattribution.} Even when an action certainly executed, the change that followed may have been caused by something else, such as an enemy's move, a timer, or a physics event. A learning layer that turns ``I pressed jump and then survived'' into the rule ``jumping here keeps me alive'' is mining correlations from a non-experimental log~\citep{holland1986,pearl2009}.
Errors of types (ii) and (iii) are particularly harmful for cross-episode learning. A rule distilled from misattributed outcomes is frozen and reused, so the same mistake repeats in every later episode.

In this report we present \textbf{RSIGames-Play}~\citep{rsiplay}, an open-source framework designed around these failure modes. It connects games through \emph{adapters}, grounds every claim about an action in a \emph{receipt} from the game, and accepts a cross-episode rule only on \emph{paired evidence} whose execution is receipt-confirmed. The design follows the end-to-end argument~\citep{endtoend}. Only the endpoint that owns the physical effect, here the game, can confirm that effect, so the runtime never records more than the game has confirmed. We call the resulting interface the \textbf{receipt-grounded execution (RGE) contract}. We describe the contract, the learning interface built on top of it, and the limits of both, and then examine the public evidence the project has produced so far. The report is organized around four research questions.

\begin{itemize}[leftmargin=2.2em]
  \item[\textbf{RQ1}] \textbf{Contract.} What must a game-agent framework guarantee, and what must it delegate or decline to guarantee, for a claim that ``action $a$ had effect $y$'' to be trustworthy under real-time play, crashes, and session changes? (\cref{sec:model,sec:arch,sec:contract})
  \item[\textbf{RQ2}] \textbf{Learning.} Can a learning layer that accepts only receipt-backed, paired evidence produce a working controller for an unfamiliar real-time game from empty knowledge, and what does such a result establish? (\cref{sec:learning,sec:cairnfall})
  \item[\textbf{RQ3}] \textbf{Verification.} Which claims can a third party verify offline, without game binaries or model access, and at which level of reproducibility? (\cref{sec:offline})
  \item[\textbf{RQ4}] \textbf{Cost.} What does the contract cost at run time in latency and model calls? (\cref{sec:runtime})
\end{itemize}

\paragraph{Contributions} This report makes the following contributions.
\begin{enumerate}[leftmargin=1.6em]
  \item \textbf{The receipt-grounded execution contract} (\cref{sec:model,sec:contract}). A two-function adapter interface with session- and revision-stamped snapshots and expiring intents. It has a seven-status receipt lattice with three explicitly unresolved states, write-ahead persistence of intents, optional reconciliation from durable game evidence, and a detached-intent rule for session changes. We state six properties the runtime enforces and four it explicitly does not, and we map each failure window to its resolution.
  \item \textbf{An evidence-checked learning interface} (\cref{sec:learning}). It has a trace reader that sees only observations and receipts, a proposal validator that requires cited completion receipts and pre-declared two-arm predictions, and a comparison checker whose default verdict is \emph{unknown}. We give the algorithms, the complete list of conditions that yield \emph{unknown}, and what \emph{supported} and \emph{refuted} do and do not license.
  \item \textbf{An end-to-end, hash-committed case study} (\cref{sec:cairnfall}). In CAIRNFALL, a real-time boss ladder, a learner that started from empty knowledge produced a 17-rule frozen controller in 18 games and 21 paired trials, which won 28 of 30 sealed-seed games. We verify the freeze, protocol, and seed commitments and recount the ledgers. We also report two factors that limit the claim, namely the learner's information access and the missing comparator.
  \item \textbf{Offline verification and a reproducibility ladder} (\cref{sec:offline}). We replay 62 archived episodes (1,050 native steps) transition by transition, reproduce a receipt-derived rule's held-out precision on 53 unseen layouts, re-run the full test suite, verify the first paired evaluation of a frozen rule (8 games, at ceiling), and organize all claims into three reproducibility levels, namely artifact integrity (R0), native-transition replay (R1), and live re-execution (R2).
  \item \textbf{Measured run-time behavior and explicit boundaries} (\cref{sec:runtime,sec:discussion}). Latency measurements show how the runtime reacts to mid-action events. A catalogue of failure modes and non-guarantees covers exactly-once execution, hidden state, real-time liveness, and showcase \vs benchmark status.
\end{enumerate}

\paragraph{Summary of findings} Under the contract, three kinds of error that would otherwise go unnoticed become visible. Stale intents are rejected at the execution boundary, and lost or ambiguous outcomes stay \emph{unresolved} instead of being promoted to success. Learning claims without confirmed execution or a reproducible start are returned as \emph{unknown}. Under this discipline, a learner wrote a controller that won 28/30 sealed games of an unfamiliar real-time game. This result comes from a single candidate evaluated with generous information access. It does not show that the learning procedure beats alternatives, and \cref{sec:cf-reading} explains why. All evidence that does not require the original game or model replays exactly offline. The first paired test of a frozen rule (LavaGap) runs end to end but cannot show a gain, because the adapter already tells the agent what the rule says. On a commercial game, GPT-6.2 Sol played 15.16 hours of GTA VI story mode through the contract without human intervention (\cref{sec:showcases}). We consider the interface, which makes claims like these checkable, to be the main contribution of the framework.

\begin{table}[t]
\centering
\caption{\textbf{Design elements of related agent frameworks for games.} \cmark\ = documented as a first-class element of the public design; \pmark\ = partial, implicit, or in a sub-component; \xmark\ = not described. ``Receipt'' = an execution confirmation tied to a specific intent ID and session; ``unknown state'' = an explicit outcome distinct from success and failure; ``paired evidence'' = learning claims checked by a controlled two-arm comparison from the same start. The marks summarize each paper's own description and do not evaluate the systems.}
\label{tab:frameworks}
\small
\setlength{\tabcolsep}{3.5pt}
\resizebox{\textwidth}{!}{%
\begin{tabular}{@{}lcccccccc@{}}
\toprule
 & Real-time & Stale-intent & Intent & Unknown & Crash & Cross-episode & Paired & Frozen, \\
Framework & play & rejection & receipts & state & recovery & learning & evidence & hashed rules \\
\midrule
Voyager~\citep{voyager} & \xmark & \xmark & \pmark & \xmark & \xmark & \cmark & \xmark & \pmark \\
Cradle~\citep{cradle} & \pmark & \xmark & \xmark & \xmark & \xmark & \pmark & \xmark & \xmark \\
Reflexion~\citep{reflexion} & \xmark & \xmark & \xmark & \xmark & \xmark & \cmark & \xmark & \xmark \\
ExpeL~\citep{expel} & \xmark & \xmark & \xmark & \xmark & \xmark & \cmark & \xmark & \pmark \\
ACE~\citep{ace} & \xmark & \xmark & \xmark & \xmark & \xmark & \cmark & \xmark & \xmark \\
Modular harness~\citep{modular} & \pmark & \xmark & \xmark & \xmark & \xmark & \pmark & \xmark & \xmark \\
Lumine 2~\citep{lumine2} & \cmark & \xmark & \xmark & \xmark & \xmark & \xmark & \xmark & \xmark \\
\textbf{RSIGames-Play (this report)} & \cmark & \cmark & \cmark & \cmark & \cmark & \cmark & \cmark & \cmark \\
\bottomrule
\end{tabular}}
\end{table}

\paragraph{Scope} We do not claim to have invented receipts, idempotent requests, or leases~\citep{rpc,leases,helland2012}, skill libraries~\citep{voyager}, or experience distillation~\citep{expel,ace}. We also do not claim that the framework already runs ranked tasks on commercial games. Six commercial titles appear only as recorded showcases with candidate control layers. A 15-hour GTA VI story run, recorded after the pinned commit, went through the contract, but it is an unranked showcase and has not been released yet (\cref{sec:showcases}). We do not claim recursive self-improvement. In the current design the learning procedure is fixed and only the rules change. Changing how rules are proposed and selected is left to future work. Model names are the labels recorded at run time, and we did not authenticate them against provider snapshots. The benchmark data produced with this framework are analyzed in a companion report on RSIGames-PlayBench.

\section{Related Work}
\label{sec:related}

\subsection{Language-model agents in games and interactive environments}
LLM agents interleave reasoning and acting~\citep{react,cot}, search over reasoning paths~\citep{tot}, and act through tools and code~\citep{toolformer,codeaspolicies}. In Minecraft they accumulate executable skills and multimodal memory~\citep{voyager,jarvis1}. Cradle plays commercial games through screenshots and keyboard and mouse events~\citep{cradle}. SIMA follows instructions across many 3D worlds~\citep{sima}. Cicero combines language and strategic planning in Diplomacy~\citep{cicero}. Recent vision-language-action models trained on large gameplay corpora play long commercial games in real time~\citep{gamer,lumine2}. Surveys organize the design space~\citep{gameagentsurvey,llmgamessurvey}, and the CoALA framework describes agents in terms of memory, action space, and decision procedure~\citep{coala}. RSIGames-Play is complementary to model-centric work. It does not train a policy, and any model that supports streaming chat completions with tool calls can drive it. It focuses on the \emph{boundary} between model decisions and game effects, and on what can be learned from actions that cross it.

\subsection{Harnesses, fast and slow control, and real time}
How much to delegate to the model versus a fast controller is an old question in robotics and game AI. Subsumption architectures layer reflexes under deliberation~\citep{brooks1986}. Options formalize temporally extended actions~\citep{options}. Shields restrict a learned policy to safe actions at run time~\citep{shielding}. Dual-process language agents pair a fast executor with a slow planner~\citep{swiftsage}. For LLM game agents, the modular harness of \citet{modular} shows that perception, memory, and reasoning modules help in different games. Realtime-Bench separates wall-clock, paused-clock, and token-clock settings to expose the cost of inference latency~\citep{realtimebench}, and VideoGameBench offers a variant that pauses the game while the model thinks~\citep{videogamebench}. RSIGames-Play keeps the clock running and handles latency with expiring, revision-checked intents. Continuous actions are owned by the game and can be reviewed, replaced, or cancelled mid-flight. In the CAIRNFALL experiment, the learner-written per-tick rules act only inside offense windows that the slower model reserves, a structure closely related to shielding.

\subsection{Learning from experience without weight updates}
Agents can improve across episodes by storing experience in text or code. Reflexion keeps verbal self-critiques~\citep{reflexion}. ExpeL extracts and retrieves insights~\citep{expel}. CLIN keeps a causal memory~\citep{clin}. Agent Workflow Memory induces workflows~\citep{awm}. Generative agents reflect over a memory stream~\citep{generativeagents}, and MemGPT manages memory tiers~\citep{memgpt}. Dynamic Cheatsheet and Agentic Context Engineering grow a persistent playbook through generation, reflection, and curation~\citep{dynamiccheatsheet,ace}. SkillsBench measures when curated and self-generated skills help~\citep{skillsbench}, and code-writing learners emit executable skills and reward functions~\citep{voyager,eureka}. Our learning layer belongs to this family and differs mainly in the evidence it requires. A learned rule must cite receipts showing that the action completed, and a claim about an action's effect must hold up in a pre-declared two-arm comparison from a reproducible start. Without such a comparison, a playbook entry only records what followed an action and says nothing about what the action caused~\citep{holland1986}.

\subsection{Self-improvement and recursive self-improvement}
The idea of machines that improve their own improvement procedure goes back to \citet{good1965}. G\"odel machines formalize provably beneficial self-rewrites~\citep{godelmachine}. Practical systems bootstrap reasoning~\citep{star}, recursively improve their own scaffolding~\citep{stop}, search over agent designs~\citep{adas}, evolve self-modifying coding agents under empirical validation~\citep{dgm}, and evolve programs with language-model mutations~\citep{alphaevolve}. Our design takes two points from this literature. First, improvements must be validated on fresh tasks, otherwise self-improvement tends to degenerate into overfitting or specification gaming~\citep{skalse2022,lehman2020,goodhart,concreteproblems}. Second, the improvement procedure should be versioned and revertible. RSIGames-Play applies both to rules, which are frozen, hashed, and retested on held-out starts. It defers the recursive step, changing how rules are proposed and selected, to future work with explicit success criteria (\cref{sec:rsi}).

\subsection{Execution semantics in distributed systems}
The problems addressed by our contract are well studied in distributed systems. Remote procedure calls distinguish at-most-once from at-least-once semantics and identify calls to suppress duplicates~\citep{rpc}. Leases bound how long a grant remains valid~\citep{leases}, and deadlines in real-time scheduling bound when work is still useful~\citep{liu1973}. Logical clocks order events without a global clock~\citep{lamport1978}. Write-ahead logging makes intent durable before effect~\citep{aries}. Impossibility and failure-detector results explain why a crashed or slow participant cannot always be distinguished from a failed one~\citep{flp,chandra1996}. Idempotence keys make retries safe only when the receiver remembers them~\citep{helland2012}. The end-to-end argument says correctness checks belong at the endpoints that own the effect~\citep{endtoend}. We reuse these ideas and do not claim them as new. Game agents differ in three respects. The ``server'' is a game engine whose physical effects may be continuous, partial, or interrupted, the client is a slow and stochastic model, and the log of outcomes later becomes training data for a learner. Runtime verification~\citep{leucker2009} and deterministic record-and-replay~\citep{revirt} inform our offline replay checks.

\subsection{Evaluation, integrity, and reproducibility}
Evaluations of agents need proper holdouts, cost reporting, and statistical care~\citep{agentsmatter,errorbars,agarwal2021,henderson2018}. Benchmark checklists and integrity instrumentation guard against flawed tasks and reward tampering~\citep{abc,betterbench,benchshield}. Game-agent benchmarks such as BALROG, lmgame-Bench, and Orak measure playing ability under fixed harnesses~\citep{balrog,lmgame,orak}. Prompt injection shows that the content an agent reads can act as instructions~\citep{greshake2023}, and LM-emulated sandboxes probe the risks of tool use~\citep{toolemu}. Both bear on our assumption that the adapter is trusted. Reproducibility programs ask for pinned code and data, artifact availability, and model-free verification paths~\citep{pineau2021,collberg2016,sculley2015}. Containers help but do not settle licensing~\citep{boettiger2015}. Hosted models drift over time~\citep{chatgptdrift}. Hash commitments to sealed test material~\citep{blum1983} and preregistration~\citep{nosek2018} separate test design from test outcome, and our CAIRNFALL analysis (\cref{sec:cairnfall}) applies them. Reported win rates use binomial intervals~\citep{wilson1927,clopper1934}.

\subsection{Game environments}
The offline replays in this report use Gymnasium's Taxi and MiniGrid environments~\citep{gymnasium,gym,minigrid}. They continue a long line of game benchmarks for learning agents~\citep{ale,dqn,procgen}, and classic results in games such as Go~\citep{alphago} motivate long-horizon settings. The companion PlayBench report covers Super Mario Bros.\ evaluation with this framework~\citep{rsibench}.

\section{Problem Model and Design Principles}
\label{sec:model}

\subsection{Actors and timing}
\begin{figure}[t]
\centering
\begin{tikzpicture}[font=\sffamily\scriptsize, x=1.05cm, y=0.82cm,
  lane/.style={draw=cnline, fill=#1, minimum height=0.62cm, anchor=west},
  ev/.style={circle, fill=#1, inner sep=1.6pt},
  m/.style={-{Stealth[length=4pt]}, #1, thick}]
\foreach \y/\n/\c in {0/Game/cngray!10, -1/Adapter/cnteal!8, -2/Runtime/cnblue!7, -3/Model/cnorange!8} {
  \node[lane=\c, minimum width=14.3cm] at (0.6,\y) {};
  \node[anchor=east, font=\sffamily\scriptsize\bfseries] at (0.55,\y) {\n};}
\foreach \x/\r in {1.0/r7, 3.6/r8, 6.4/r9, 9.4/r10, 12.6/r11} {\node[ev=cngray] at (\x,0) {}; \node[above, font=\sffamily\tiny] at (\x,0.12) {\r};}
\draw[thick, cngray] (0.8,0) -- (14.6,0);
\draw[m=cnteal] (1.0,0) -- (1.1,-1); \draw[m=cnblue] (1.1,-1) -- (1.3,-2) node[midway, right, font=\sffamily\tiny]{snapshot r7, valid 1.5 s};
\draw[m=cnorange] (1.3,-2) -- (1.6,-3);
\draw[cnorange, line width=2.2pt, opacity=0.35] (1.6,-3) -- (4.6,-3); \node[font=\sffamily\tiny, text=cnorange] at (3.1,-3.35) {model thinks ($\sim$3 s)};
\draw[m=cnorange] (4.6,-3) -- (4.8,-2) node[midway, left, font=\sffamily\tiny]{intent \#41 (r7)};
\node[draw=cnred, fill=white, font=\sffamily\tiny, text=cnred, inner sep=1.5pt] at (5.35,-1.45) {\texttt{rejected}: revision r8 $\neq$ r7};
\draw[m=cnred, dashed] (4.8,-2) -- (5.3,-1.62);
\draw[m=cnblue] (6.5,-1) -- (6.6,-2); \draw[m=cnorange] (6.6,-2) -- (6.8,-3);
\draw[cnorange, line width=2.2pt, opacity=0.35] (6.8,-3) -- (8.4,-3);
\draw[m=cnorange] (8.4,-3) -- (8.6,-2) node[midway, left, font=\sffamily\tiny]{intent \#42 (r9)};
\node[draw=cnblue, fill=white, font=\sffamily\tiny, inner sep=1.5pt] (wal) at (8.95,-2.45) {persist \#42};
\draw[m=cnteal] (8.9,-2) -- (9.1,-1) node[midway, right, font=\sffamily\tiny]{act};
\draw[m=cnteal] (9.15,-1) -- (9.35,0);
\node[draw=cnteal, fill=white, font=\sffamily\tiny, inner sep=1.5pt] at (10.25,-1.42) {\texttt{accepted} \#42};
\fill[cnred, opacity=0.08] (9.4,0.35) rectangle (11.6,-3.45);
\node[font=\sffamily\tiny, text=cnred, align=center] at (10.5,-3.75) {crash / timeout window:\\ effect may or may not have happened};
\draw[cngray, line width=3pt, opacity=0.5] (9.4,0) -- (12.6,0); \node[font=\sffamily\tiny, text=cngray] at (11.0,0.32) {game executes \#42 (continuous)};
\draw[m=cnteal] (12.6,0) -- (12.8,-1) node[midway, right, font=\sffamily\tiny]{native evidence};
\node[draw=cngreen, fill=white, font=\sffamily\tiny, text=cngreen, inner sep=1.5pt] at (13.55,-1.5) {\texttt{completed} \#42};
\draw[m=cnblue] (12.85,-1) -- (13.05,-2) ;
\node[font=\sffamily\tiny, text=cnblue, anchor=west] at (13.1,-2.2) {release \#42};
\end{tikzpicture}
\caption{\textbf{Timeline of two intents in a real-time episode.} Each lane is one actor. The model reads snapshot r7 and thinks for about three seconds while the game advances to r8. Its intent \#41 is \emph{rejected} at the execution boundary because the revision changed. A fresh decision on r9 produces intent \#42. The runtime persists it before dispatch, and the adapter first reports \texttt{accepted}. The game then executes a continuous action. If the process crashes inside the shaded window, the intent is counted neither as failed nor as completed. It stays pending until matching native evidence arrives or the session ends. Only a terminal receipt carrying \#42's ID and session releases it.}
\label{fig:timeline}
\end{figure}
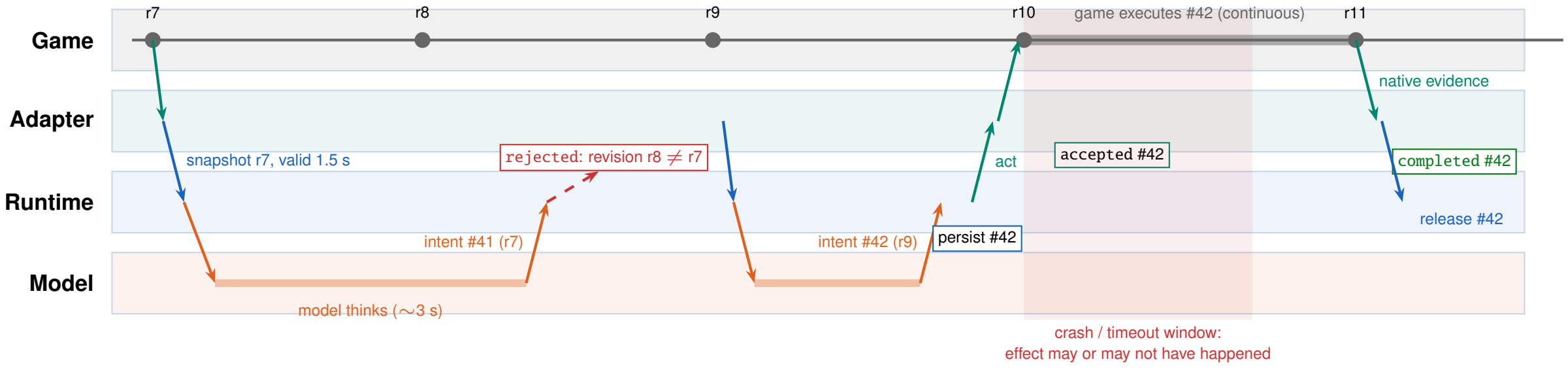

Four actors share an episode (\cref{fig:timeline}). The \emph{game} owns the world state, including state no player can see, and advances on its own clock. The \emph{adapter} is trusted local code that reads the game, exposes what a player could know, and submits native inputs. The \emph{runtime} samples the adapter continuously, hosts the model's tools, persists intents, and records the trace. The \emph{model} reads the latest snapshot and chooses actions through tool calls, with latencies of hundreds of milliseconds to several seconds. A fifth actor, the \emph{learner}, works between episodes on the recorded trace.

\subsection{Definitions}
\begin{definition}[Snapshot]
A ready snapshot is a record $o = (\sigma, \rho, t, \tau, g, F, A, r)$ produced by \code{observe}. It contains a non-empty session identifier $\sigma$ (which changes on restart), a non-empty revision $\rho$ (which changes whenever choices, preconditions, or the goal change), the game-side sampling time $t$, a validity period $\tau > 0$, a goal $g$, player-visible facts $F$, a menu $A$ of actions with unique non-empty IDs, and optionally the latest receipt $r$. The runtime treats $o$ as stale if the current time leaves $[t - 0.5\,\text{s},\, t+\tau]$.
\end{definition}

\begin{definition}[Intent]
An intent is $\iota = (\textit{id}, \sigma, \rho, a, e)$, optionally with a subgoal, goal ID, situation key, or parent ID. It asks to execute action $a \in A$ of snapshot $(\sigma, \rho)$ before the expiry time $e$. Its ID is unique within the session.
\end{definition}

\begin{definition}[Receipt]
A receipt is $\kappa = (\textit{id}, \sigma, s, \ldots)$ with status $s \in \mathcal{S} = \mathcal{T} \cup \mathcal{U}$. The terminal statuses are $\mathcal{T} = \{\texttt{completed}, \texttt{failed}, \texttt{cancelled}, \texttt{rejected}\}$ and the unresolved statuses are $\mathcal{U} = \{\texttt{accepted}, \texttt{running}, \texttt{unknown}\}$. A receipt \emph{matches} an intent iff their $(\textit{id}, \sigma)$ pairs are equal. Additional fields carry native evidence, such as positions, effects, interruption confirmations, or route summaries.
\end{definition}

\begin{definition}[Effect claim]
An effect claim ``$a$ changed fact $f$ from $u$ to $v$'' is \emph{execution-grounded} if a matching \texttt{completed} receipt exists for an intent with action $a$. It is \emph{causally supported} only if, in addition, a pre-declared comparison from the same reproducible start shows different values of $f$ under $a$ and under a control, as predicted (\cref{sec:learning}).
\end{definition}

Definition~4 separates two questions that are often conflated, namely whether the action happened (execution) and whether it made a difference (effect). Receipts answer the first question. The second needs an experiment~\citep{holland1986,rubin1974}.

\subsection{Design principles}
The framework follows six design principles. The project's design notes record each principle together with its assumption, its cost, and the signal that would lead us to revisit it. Below we list the principles with their main cost.
\begin{enumerate}[label=\textbf{P\arabic*},leftmargin=2.2em]
  \item \textbf{The game confirms effects.} Only native evidence from the game can confirm a physical effect. HTTP success, a returned tool call, or an adapter's acceptance is not confirmation. \emph{Cost:} actions stay pending while evidence is outstanding.
  \item \textbf{Re-check at the execution boundary.} An intent is validated against the latest snapshot at the last moment, including session, revision, expiry, goal, situation, and membership in the current action menu. \emph{Cost:} fast-changing scenes cause rejections and re-decisions, which can hurt liveness.
  \item \textbf{Durable intent before effect.} The runtime writes the intent to disk with \code{fsync} before calling the adapter, and holds an exclusive lock on the environment directory~\citep{aries}. \emph{Cost:} one writer per local game session.
  \item \textbf{Unknown is neither failure nor success.} A crash, timeout, or invalid receipt yields \texttt{unknown}. An unresolved intent blocks new actions in the same session until it is reconciled or the session ends. \emph{Cost:} an environment can wait indefinitely if the adapter loses evidence.
  \item \textbf{Learners see receipts but not model rationales.} The learning layer reads observations and action-tool events, never model prompts or reasoning. \emph{Cost:} rules cannot use the model's stated intentions.
  \item \textbf{Default to unknown.} A learning comparison returns \emph{supported} or \emph{refuted} only when start state, sessions, and execution are all confirmed. Otherwise it returns \emph{unknown}, which carries no positive result.
\end{enumerate}

\subsection{Threat model and assumptions}
The adapter is trusted local code chosen by whoever launches the run. It is assumed to describe sessions, revisions, and timing consistently, to read state from the game or its state directory rather than module variables, and to report receipts truthfully. A malicious or buggy adapter can fabricate receipts, since the runtime only checks their structure and whether they match an intent. The model is treated as untrusted, and its outputs are validated. An action ID must be in the current menu and an intent must be fresh. The model's \emph{inputs} may contain text originating from the game, so prompt-injection risks~\citep{greshake2023} are mitigated only by the restricted tool surface. One runtime process owns a given game session. Concurrent writers are out of scope. In learning experiments the learner is an API model that sees only the packets the harness sends. Whether it may read game source is an experimental condition that must be disclosed (\cref{sec:cairnfall}).

\section{System Architecture}
\label{sec:arch}

\subsection{Two layers}
\begin{figure}[t]
\centering
\includegraphics[width=\textwidth]{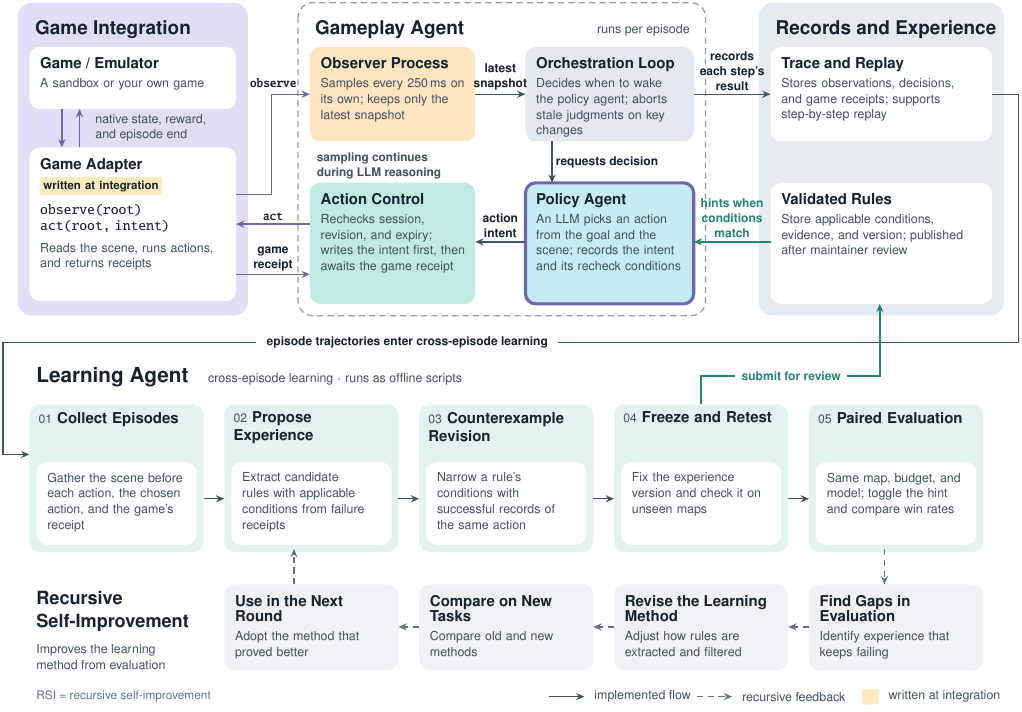}
\caption{\textbf{Framework overview.} \emph{Top:} the gameplay layer runs one episode online. The adapter is the only game-specific code (yellow). The observer samples every 250\,ms while the policy agent reasons, and action control re-checks and persists each intent before it waits for the game's receipt. \emph{Middle:} the learning agent runs across episodes as offline scripts, from collection to paired evaluation. Validated rules return to the policy agent as hints after maintainer review. All five stages are implemented, and the paired evaluation has its first run in \cref{sec:lavagap}. \emph{Bottom:} the recursive self-improvement loop (dashed) is planned. This report examines the gameplay layer's contract (\cref{sec:contract}), the receipt-level checks of the learning layer (\cref{sec:learning}), and a learning-layer experiment run end to end (\cref{sec:cairnfall}).}
\label{fig:framework}
\end{figure}

\Cref{fig:framework} gives an overview of the framework. The \emph{gameplay layer} runs one episode online. The model picks actions from the goal, state, and hints, the runtime samples and re-checks, and the adapter submits native inputs and returns receipts. The \emph{learning layer} runs across episodes, mostly as offline scripts. It collects traces, proposes conditional rules, narrows them with counterexamples, freezes and retests them, evaluates them in pairs, and publishes a version that the adapter can enable as experience hints. The planned recursive loop would revise how proposal and narrowing work.

\subsection{Processes and persistent state}
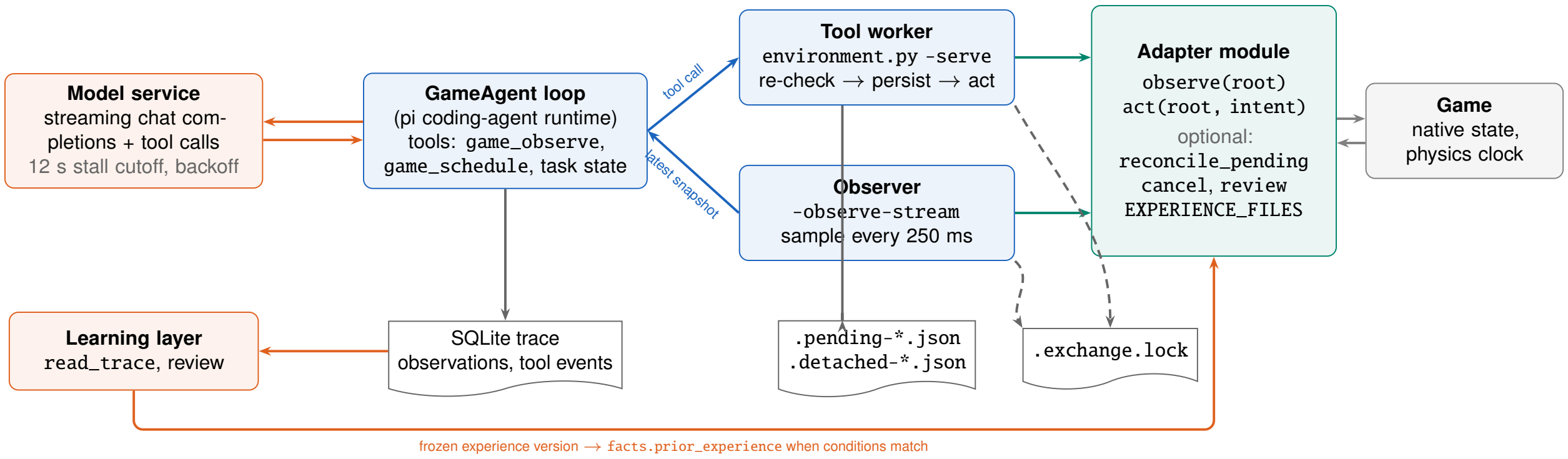
\begin{figure}[t]
\centering
\resizebox{\textwidth}{!}{%
\begin{tikzpicture}[font=\sffamily\scriptsize,
  proc/.style={draw=#1, fill=#1!8, rounded corners=3pt, align=center, inner sep=4pt, minimum height=1.1cm},
  file/.style={draw=cngray, fill=white, align=center, inner sep=3pt, tape, tape bend top=none, minimum height=0.7cm},
  arr/.style={-{Stealth[length=4pt]}, thick, #1}, arr/.default=cngray]
\node[proc=cnorange, text width=2.7cm] (model) at (0,0) {\textbf{Model service}\\ streaming chat completions + tool calls\\ \textcolor{cngray}{12 s stall cutoff, backoff}};
\node[proc=cnblue, text width=3.0cm] (agent) at (4.3,0) {\textbf{GameAgent loop}\\ (pi coding-agent runtime)\\ tools: \texttt{game\_observe},\\ \texttt{game\_schedule}, task state};
\node[proc=cnblue, text width=2.9cm] (worker) at (8.6,0.85) {\textbf{Tool worker}\\ \texttt{environment.py --serve}\\ re-check $\to$ persist $\to$ act};
\node[proc=cnblue, text width=2.9cm] (obs) at (8.6,-0.95) {\textbf{Observer}\\ \texttt{--observe-stream}\\ sample every 250 ms};
\node[proc=cnteal, text width=2.55cm, minimum height=2.9cm] (adapter) at (12.5,0) {\textbf{Adapter module}\\[2pt] \texttt{observe(root)}\\ \texttt{act(root, intent)}\\[2pt] \textcolor{cngray}{optional:}\\ \texttt{reconcile\_pending}\\ \texttt{cancel}, \texttt{review}\\ \texttt{EXPERIENCE\_FILES}};
\node[proc=gray, text width=2.0cm] (game) at (15.4,0) {\textbf{Game}\\ native state,\\ physics clock};
\node[file] (pending) at (8.6,-2.55) {\texttt{.pending-*.json}\\ \texttt{.detached-*.json}};
\node[file] (lock) at (11.3,-2.55) {\texttt{.exchange.lock}};
\node[file] (trace) at (4.3,-2.55) {SQLite trace\\ observations, tool events};
\node[proc=cnorange, text width=2.6cm, minimum height=0.9cm] (learn) at (0,-2.55) {\textbf{Learning layer}\\ \texttt{read\_trace}, review};
\draw[arr=cnorange] ([yshift=3pt]agent.west) -- ([yshift=3pt]model.east);
\draw[arr=cnorange] ([yshift=-3pt]model.east) -- ([yshift=-3pt]agent.west);
\draw[arr=cnblue] (agent.east) -- node[above, font=\sffamily\tiny, sloped]{tool call} (worker.west);
\draw[arr=cnblue] (obs.west) -- node[below, font=\sffamily\tiny, sloped]{latest snapshot} (agent.east);
\draw[arr=cnteal] (worker.east) -- (adapter.west |- worker.east);
\draw[arr=cnteal] (obs.east) -- (adapter.west |- obs.east);
\draw[arr=gray] ([yshift=4pt]adapter.east) -- ([yshift=4pt]game.west);
\draw[arr=gray] ([yshift=-4pt]game.west) -- ([yshift=-4pt]adapter.east);
\draw[arr] (worker.south) ++(-0.4,0) -- ++(0,-0.1) |- ([xshift=-0.4cm]pending.north);
\draw[arr, densely dashed] (worker.south east) to[out=-60,in=90] (lock.north);
\draw[arr, densely dashed] (obs.south east) to[out=-40,in=120] (lock.north west);
\draw[arr] (agent.south) -- (trace.north);
\draw[arr=cnorange] (trace.west) -- (learn.east);
\draw[arr=cnorange, rounded corners=3pt] (learn.south) -- ++(0,-0.45) -| node[pos=0.25, below, font=\sffamily\tiny, text=cnorange]{frozen experience version $\to$ \texttt{facts.prior\_experience} when conditions match} (adapter.south);
\end{tikzpicture}}
\caption{\textbf{Processes and persistent state of the gameplay layer.} The observer and the tool worker load the same adapter module and serialize every exchange through an exclusive lock. The worker persists each intent before calling \code{act}. A session change turns an unresolved intent into a detached record with unknown effect. The GameAgent loop records prefetched observations and tool events in an SQLite trace, the only input the learning layer reads. Frozen experience returns to the game side through the adapter, which injects matching rules into the snapshot.}
\label{fig:processes}
\end{figure}

\Cref{fig:processes} refines the gameplay layer into the processes and files that implement it. Three properties matter for the contract.

\paragraph{Separate sampling and acting} An observer process calls \code{observe} on a fixed cadence (250 ms by default) and keeps only the latest snapshot. A long-lived tool worker serves the model's tool calls, one JSON request and one receipt per line, through the same environment module. Sampling therefore continues while the model thinks, and a completed action wakes the observer for an immediate re-read. If the worker errors, times out (7 s per adapter call), emits stray output, or sees the adapter file change, it is replaced. The next call pays about 150 ms to start a fresh process. Replacing a worker does not imply that an in-flight action failed to execute. Such actions are tracked by the pending-intent file described below.

\paragraph{Exclusive exchange} Every exchange with the adapter, whether a refresh or an action, takes an exclusive file lock on the environment directory (POSIX \code{flock}). The runtime therefore assumes a single writer per game session. Data directories must lie inside the project but outside the runtime and adapter code.

\paragraph{Durable intent and trace} Before dispatch, the intent is written atomically with \code{fsync} to a per-adapter pending file (\texttt{.pending-}\allowbreak\texttt{<adapter>.json}). Mid-action assessments, detached intents, and task state are written the same way. Everything the model saw and did is recorded in an SQLite trace, including prefetched observations and tool start and end events with arguments and receipts. The monitor reads this trace for live inspection, and the learning layer reads it afterwards.

\subsection{Responsibility allocation}
\Cref{tab:responsibility} states who owns what. The split puts game knowledge, legality, deduplication, and truthful receipts in the adapter. Orchestration, freshness checks, persistence, and the trace go to the runtime. Only the game owns physical effects. This follows the end-to-end argument~\citep{endtoend}. Because the runtime cannot confirm what only the game knows, it stores and checks claims about effects but never produces them itself.

\begin{table}[t]
\centering
\caption{\textbf{Responsibility allocation.} ``Must'' items are required for the contract's properties to hold (\cref{sec:properties}). Optional hooks extend recovery and mid-action control.}
\label{tab:responsibility}
\small
\begin{tabularx}{\textwidth}{@{}l Y Y@{}}
\toprule
Party & Must & Must not / is not responsible for \\
\midrule
Game & Own world state and physical effects; produce native evidence of outcomes & -- \\
Adapter & Expose player-visible state with session, revision, sample time, and validity; re-check intents at the execution boundary; deduplicate by intent ID; echo ID and session in receipts; report \texttt{accepted}/\texttt{running} until native confirmation; read state from \code{root} or the game, not module variables & Fabricate receipts; claim completion on acceptance; cache the live scene in memory \\
Runtime & Validate snapshots; reject stale or off-menu intents; persist intents before dispatch; hold unresolved intents until matching terminal evidence; detach intents on session change; record observations and tool events & Decide game semantics; infer completion from silence, timeouts, or worker replacement \\
Model & Choose among offered action IDs; may observe, hold, assess, or schedule a timed review & Invent actions outside the menu; bypass freshness checks \\
Learner & Read observations and receipts; propose rules with cited completion receipts; pre-declare paired comparisons & Read model prompts or reasoning; claim effects without confirmed execution \\
\bottomrule
\end{tabularx}
\end{table}

\subsection{Implementation footprint}
At the pinned commit the code base is small (\cref{tab:loc}). The runtime core, the boundary that implements the contract, is under 1,850 non-blank lines across Python and Node, and the evidence-checked learning interface is under 500. The largest components are the CAIRNFALL experiment, including its Godot host and rule engine, and the benchmark scorers. The project is licensed Apache-2.0. Its continuous-integration workflow runs the test suites and the offline replay.

\begin{table}[t]
\centering
\caption{\textbf{Implementation footprint at commit \texttt{100e0b9}} (non-blank, non-comment lines).}
\label{tab:loc}
\small
\begin{tabularx}{\textwidth}{@{}l r r Y@{}}
\toprule
Component & Files & Lines & Contents \\
\midrule
Runtime (Python) & 8 & 1{,}347 & environment boundary, navigation/travel, experience injection, task state, persistent GameAgent \\
Runtime (Node tools) & 3 & 484 & tool definitions, game catalogs, trace reader \\
Learning layer & 8 & 497 & trace reading, proposal validation, paired checks, review loop, LavaGap rules \\
Adapters & 6 & 903 & sandbox, Taxi, DoorWorld (MiniGrid), CitySim, CAIRNFALL v1/v2 \\
CAIRNFALL experiment & 7 & 2{,}187 & campaign, discovery, launcher, sandbox, Godot host and rule engine \\
Benchmarks and scorers & 24 & 3{,}123 & offline replay, paired play, scorers, stream evaluation \\
Tests & 22 & 2{,}438 & 94 Python and 10 Node tests \\
Launcher and monitor & 2 & 115 & \texttt{run.py}, \texttt{monitor.py} \\
\midrule
Total & 80 & 11{,}094 & \\
\bottomrule
\end{tabularx}
\end{table}

\section{The Receipt-Grounded Execution Contract}
\label{sec:contract}

\subsection{Observation: what a player could know, and until when}
\label{sec:observe}
\code{observe(root)} returns a JSON-serializable snapshot (\cref{tab:observe}). When the game is not ready, the adapter returns \code{ready: false} with a reason, while still exposing the latest receipt if an action is pending. When it is ready, the runtime validates the snapshot before anything else sees it. Session, revision, and goal must be non-empty strings. Actions must be a list of objects with unique non-empty string IDs. Mid-action relations must be \code{parallel} or \code{replace}. A situation, if present, needs a non-empty key. Sampling time and validity must be finite with validity positive. A snapshot whose age falls outside $[-0.5\,\text{s}, \tau]$ is replaced by \code{\{ready: false, reason: stale\_observation\}}. Optional route data is expanded into numbered first-step candidates using the adapter's map rather than global coordinates that the player could not know.

\begin{table}[t]
\centering
\caption{\textbf{Snapshot fields returned by \code{observe}.} Required fields are checked by the runtime on every sample; optional fields enable routing, mid-action control, and situation-driven re-decisions.}
\label{tab:observe}
\small
\begin{tabularx}{\textwidth}{@{}l c Y@{}}
\toprule
Field & Req. & Meaning \\
\midrule
\code{session}, \code{revision} & \cmark & Non-empty strings. A restart changes the session; any change that affects choices, preconditions, or the goal changes the revision. \\
\code{observed\_at}, \code{valid\_for} & \cmark & Game-side Unix sampling time and validity in seconds. \\
\code{goal}, \code{facts} & \cmark & Current goal and player-visible facts (text, position, heading, inventory, map). Completeness is the adapter's responsibility. \\
\code{actions} & \cmark & Currently selectable operations with unique IDs; may bind targets; \code{numbered: true} lets the model choose by index. \\
\code{last\_result} & -- & Latest actual receipt, matchable to an intent by ID and session. \\
\code{routes}, \code{travel} & -- & Per-landmark distance and first native action; \code{travel: true} offers a single-decision route (\cref{sec:travel}). \\
\code{ongoing} & -- & State of an in-flight action: \code{trigger}, \code{feedback}, \code{requires\_action}, control families, \code{activity}. \\
\code{situation} & -- & Strategy-relevant state with a stable \code{key}; key changes trigger re-decision and are re-checked at submission. \\
\code{blocked\_capabilities} & -- & Temporarily unavailable capabilities with reason and resume condition; the model may wait on them. \\
\bottomrule
\end{tabularx}
\end{table}

\subsection{Action: re-check, deduplicate, receipt}
\code{act(root, intent)} receives an intent with \code{id}, \code{session}, \code{revision}, \code{action}, and \code{expires\_at}, and optionally a subgoal chosen by the model. The adapter re-checks preconditions at the real execution boundary, deduplicates by intent ID, and returns a receipt that echoes the same ID and session together with one of the statuses in \cref{tab:statuses}. Long actions are tracked by the game, and \code{act} itself returns quickly.

\begin{table}[t]
\centering
\caption{\textbf{Receipt statuses and runtime behavior.} Terminal statuses release the pending intent. Unresolved statuses keep it, and the adapter must keep reporting a matching receipt in \code{last\_result} until a terminal one arrives.}
\label{tab:statuses}
\small
\begin{tabularx}{\textwidth}{@{}l l Y@{}}
\toprule
Status & Class & Runtime behavior \\
\midrule
\texttt{completed} & terminal & record; release intent; trigger immediate re-read \\
\texttt{failed}, \texttt{cancelled} & terminal & record; release intent; reason and confirmed interruption kept in short-term history \\
\texttt{rejected} & terminal & nothing executed; the model re-decides from a fresh snapshot \\
\texttt{accepted}, \texttt{running} & unresolved & keep intent; expose \code{ongoing} and in-flight controls (\code{agent:continue}, optional cancel/review) \\
\texttt{unknown} & unresolved & keep intent; produced by the runtime on adapter error, timeout, or an invalid receipt \\
\bottomrule
\end{tabularx}
\end{table}

\subsection{The exchange algorithm}
\Cref{alg:exchange} condenses the runtime's single entry point for both refreshes and actions (\nolinkurl{runtime/environment.py}). It follows the structure of a write-ahead protocol with an idempotence key~\citep{aries,helland2012}. It first resolves any outstanding intent, then validates the new request against the latest snapshot, persists, and dispatches.

\begin{algorithm}[t]
\caption{\textsc{Exchange}$(\text{adapter}, \text{root}, \text{req})$: one atomic interaction under the environment lock}
\label{alg:exchange}
\small
\begin{algorithmic}[1]
\State acquire exclusive lock on \nolinkurl{root/.exchange.lock}
\State $o \gets \textsc{ValidatedObserve}(\text{adapter}, \text{root})$ \Comment{\cref{sec:observe}; stale $\Rightarrow$ not ready}
\If{a pending intent $p$ exists}
  \State $\kappa \gets o.\text{last\_result}$
  \If{$o$ ready, same session, $\kappa$ does not match $p$, and adapter has \code{reconcile\_pending}}
    \State $\pi \gets$ \code{reconcile\_pending}(root, $p$); \textbf{if} $\pi$ matches $p$ and is terminal \textbf{then} $\kappa \gets \pi$
  \EndIf
  \If{$\kappa$ matches $p$ and $\kappa.\text{status} \in \mathcal{T}$} delete $p$ \Comment{resolved}
  \ElsIf{$o$ ready and $o.\sigma \neq p.\sigma$} write \texttt{.detached} $\{p, \text{session\_changed}, \text{effect: unknown}\}$; delete $p$
  \Else\ expose $p$ as \code{pending}/\code{ongoing}; replace menu by in-flight controls (\code{agent:continue}, cancel/review)
  \EndIf
\EndIf
\If{req is null} \Return $o$ \EndIf
\If{$o.\text{last\_result}$ matches req} \Return $o.\text{last\_result}$ \Comment{duplicate ID: no second effect}
\EndIf
\If{a pending intent remains and req is not its child} \Return \texttt{rejected}/\texttt{unresolved\_action} \EndIf
\If{$\neg o.\text{ready}$ $\lor$ now $>$ req.$e$ $\lor$ req.$\sigma \neq o.\sigma$ $\lor$ req.$\rho \neq o.\rho$ $\lor$ goal/situation changed $\lor$ req.$a \notin o.A$}
  \State \Return \texttt{rejected}/\texttt{observation\_changed}
\EndIf
\If{req has a parent} \Return \textsc{ReviewOrCancel}(req) \Comment{mid-action control, recorded as an assessment}
\EndIf
\State durably write req to \texttt{.pending} (atomic replace + \code{fsync}) \Comment{write-ahead}
\State \textbf{try} $\kappa \gets$ \code{act}(root, req with bound native action)
\State \quad \textbf{if} $\kappa$.id $\neq$ req.id $\lor$ $\kappa.\sigma \neq$ req.$\sigma$ $\lor$ $\kappa$.status $\notin \mathcal{S}$ \textbf{then raise} invalid receipt
\State \quad \textbf{if} $\kappa$.status $\in \mathcal{T}$ \textbf{then} delete \texttt{.pending}
\State \quad \Return $\kappa$
\State \textbf{except} error \Return $\{\text{id}, \text{status: unknown}, \text{reason}\}$ \Comment{intent stays pending}
\end{algorithmic}
\end{algorithm}

\subsection{State machine of an intent}
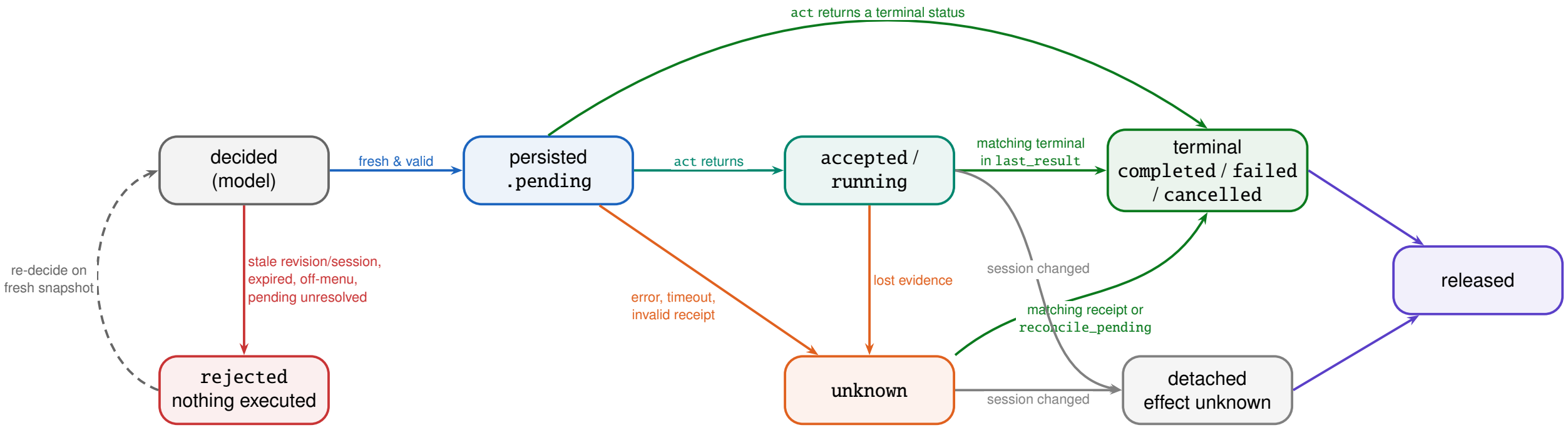
\begin{figure}[t]
\centering
\resizebox{\textwidth}{!}{%
\begin{tikzpicture}[font=\sffamily\scriptsize,
  st/.style={draw=#1, fill=#1!8, rounded corners=6pt, minimum width=2.0cm, minimum height=0.8cm, align=center, thick},
  tr/.style={-{Stealth[length=4pt]}, thick, #1},
  lbl/.style={font=\sffamily\tiny, fill=white, inner sep=1pt, align=center}]
\node[st=cngray] (dec) at (0,0) {decided\\ (model)};
\node[st=cnred] (rej) at (0,-2.6) {\texttt{rejected}\\ nothing executed};
\node[st=cnblue] (pers) at (3.6,0) {persisted\\ \texttt{.pending}};
\node[st=cnteal] (acc) at (7.4,0) {\texttt{accepted} /\\ \texttt{running}};
\node[st=cnorange] (unk) at (7.4,-2.6) {\texttt{unknown}};
\node[st=cngreen] (term) at (11.4,0) {terminal\\ \texttt{completed} / \texttt{failed}\\ / \texttt{cancelled}};
\node[st=gray] (det) at (11.4,-2.6) {detached\\ effect unknown};
\node[st=cnviolet] (rel) at (14.6,-1.3) {released};
\draw[tr=cnred] (dec) -- node[lbl, right, pos=0.5, align=left]{stale revision/session,\\ expired, off-menu,\\ pending unresolved} (rej);
\draw[tr=cngray, densely dashed] (rej.west) to[out=160,in=200] node[lbl, left]{re-decide on\\ fresh snapshot} (dec.west);
\draw[tr=cnblue] (dec) -- node[lbl, above]{fresh \& valid} (pers);
\draw[tr=cnteal] (pers) -- node[lbl, above]{\texttt{act} returns} (acc);
\draw[tr=cnorange] (pers) -- node[lbl, below left, pos=0.55]{error, timeout,\\ invalid receipt} (unk);
\draw[tr=cngreen] (pers.north) to[out=35,in=145] node[lbl, above]{\texttt{act} returns a terminal status} (term.north);
\draw[tr=cngreen] (acc) -- node[lbl, above]{matching terminal\\ in \texttt{last\_result}} (term);
\draw[tr=cnorange] (acc) -- node[lbl, right]{lost evidence} (unk);
\draw[tr=cngreen] (unk.north east) to[out=40,in=-120] node[lbl, pos=0.22, right]{matching receipt or\\ \texttt{reconcile\_pending}} (term.south);
\draw[tr=gray] (unk) -- node[lbl, below]{session changed} (det);
\draw[tr=gray] (acc.east) to[out=-10,in=170] node[lbl, pos=0.5, above]{session changed} (det.west);
\draw[tr=cnviolet] (term.east) -- (rel); \draw[tr=cnviolet] (det.east) -- (rel);
\end{tikzpicture}}
\caption{\textbf{Life of an intent.} Colored nodes are runtime states; edges are labelled with the evidence that moves an intent. While an intent is persisted and unresolved (\texttt{accepted}, \texttt{running}, or \texttt{unknown}), new non-child intents in the same session are rejected with \texttt{unresolved\_action}, and the model is offered only in-flight controls. There is no transition from \texttt{unknown} to success without matching evidence.}
\label{fig:statemachine}
\end{figure}

\Cref{fig:statemachine} shows the life of an intent as seen by the runtime. The only edges into ``released'' are a matching terminal receipt (from \code{act}, from a later \code{last\_result}, or from \code{reconcile\_pending}) and a session change, which releases ownership but records the effect as unknown. There is no edge from \texttt{unknown} to \texttt{completed} without evidence.

\subsection{Properties and non-guarantees}
\label{sec:properties}
We separate what the runtime enforces by construction (R), what holds only if the adapter honors its obligations (A), and what the design explicitly does \emph{not} provide (N).

\begin{property}[R1: No stale execution]
An intent is dispatched only if, under the lock and at dispatch time, the snapshot is ready and fresh, the session, revision, goal (and goal ID), and situation key match, the intent has not expired, and the action is on the current menu.
\end{property}
\begin{property}[R2: Write-ahead intent]
Every dispatched intent was durably persisted before \code{act} was called.
\end{property}
\begin{property}[R3: No silent success]
An intent is released as executed only on a terminal receipt that matches its ID and session. Errors, timeouts, worker replacement, and invalid receipts yield \texttt{unknown} and keep the intent.
\end{property}
\begin{property}[R4: Single outstanding intent]
While an intent is unresolved, the runtime refuses new non-child intents in the same session. Only in-flight controls (continue, cancel, review) are offered.
\end{property}
\begin{property}[R5: Duplicate suppression at the runtime]
A request whose ID and session match the current \code{last\_result} returns that receipt without calling \code{act}.
\end{property}
\begin{property}[R6: Explicit loss on session change]
If the session changes while an intent is unresolved, the intent is detached with \code{effect: unknown} and never counted as executed.
\end{property}
\begin{property}[A1--A3: Adapter-dependent]
(A1) Duplicate suppression \emph{across} crashes requires the adapter to remember processed IDs durably. (A2) Recovery after restart requires either a persistent matching \code{last\_result} or a \code{reconcile\_pending} that reads durable game evidence. (A3) The truth of a receipt is the adapter's responsibility.
\end{property}

\paragraph{Non-guarantees} \textbf{(N1)} The design does not guarantee \emph{exactly-once} physical execution. If the process dies after the game applied an input but before the adapter recorded it, a durable adapter can reconcile, and a non-durable one leaves the intent \texttt{unknown}. Echoing an ID is not by itself an at-most-once proof~\citep{rpc,helland2012}. \textbf{(N2)} The 7-second adapter timeout replaces the worker process. It does not prove that an action did not execute. \textbf{(N3)} Strict revision checks trade liveness for correctness, and in a fast-changing scene intents can be rejected repeatedly. The runtime mitigates this with continuous sampling, situation keys, and bounded re-submission, but it does not guarantee progress. \textbf{(N4)} Snapshots describe what a player could know. They do not establish equality of hidden engine state or random-number state, which matters for the learning layer (\cref{sec:learning}).

\begin{table}[t]
\centering
\caption{\textbf{Failure windows and their resolution.} Each row is a point where an interaction can be interrupted, the state the runtime is left in, and what resolves it.}
\label{tab:failures}
\small
\begin{tabularx}{\textwidth}{@{}Y Y Y l@{}}
\toprule
Failure point & Runtime state afterwards & Resolution & Property \\
\midrule
Model answers after the scene changed & request rejected (\code{observation\_changed}) & model re-decides on fresh snapshot & R1 \\
Crash before intent is persisted & nothing persisted, nothing dispatched & model re-decides & R2 \\
Crash after persist, before \code{act} & intent pending, effect did not happen & adapter reports no matching receipt; stays pending until reconciled or session changes & R3, A2 \\
Crash after the game applied the input & intent pending, effect happened & \code{reconcile\_pending} from durable game evidence, else \texttt{unknown} persists & R3, A2, N1 \\
Adapter call times out (7 s) & worker replaced; receipt \texttt{unknown} & matching \code{last\_result} or reconciliation & R3, N2 \\
Adapter returns a receipt with wrong ID/session & \texttt{unknown} (invalid receipt) & as above & R3 \\
Same intent submitted twice & stored receipt returned, no second call & -- & R5, A1 \\
Game restarted (new session) & intent detached, effect unknown & model starts fresh in the new session & R6 \\
Model stream stalls $>$12 s & model request aborted, backoff from 1 s & re-decide on latest snapshot; submitted actions still confirmed by receipt & R3 \\
\bottomrule
\end{tabularx}
\end{table}

\subsection{Contract probes executed for this report}
\label{sec:probes}
To make these properties concrete, we drove the runtime's \textsc{Exchange} function with the repository's 37-line sandbox adapter (a marker that advances toward a destination). The probes were model-free and deterministic, and we injected faults by replacing the adapter's \code{act} (\cref{tab:probes}). All ten probes behave as specified. \Cref{lst:probe} shows three of the exchanges verbatim; all are in \cref{app:probes}.

\begin{table}[t]
\centering
\caption{\textbf{Contract probes} (executed for this report against \nolinkurl{runtime/environment.py} at commit \texttt{100e0b9} with \nolinkurl{adapters/sandbox.py}; faults injected by replacing \code{act}).}
\label{tab:probes}
\small
\begin{tabularx}{\textwidth}{@{}l Y Y c@{}}
\toprule
\# & Probe & Observed outcome & Property \\
\midrule
P1 & Ready snapshot & session \texttt{s-001}, revision \texttt{"0"}, menu \{\code{advance}\}, validity 30 s & -- \\
P2 & Fresh valid intent \texttt{i-41} & \texttt{completed}, position 1; pending file removed & R2, R3 \\
P3 & Resubmit \texttt{i-41} & identical receipt returned; position unchanged & R5 \\
P4 & New intent on old revision & \texttt{rejected} / \code{observation\_changed} & R1 \\
P5 & Expired intent & \texttt{rejected} / \code{observation\_changed} & R1 \\
P6 & Action not on menu (\code{teleport}) & \texttt{rejected} / \code{observation\_changed} & R1 \\
P7 & \code{act} raises after persist & \texttt{unknown}; intent \texttt{i-45} persisted; next snapshot shows \code{pending}, \code{ongoing.trigger = awaiting\_receipt}, menu \{\code{agent:continue}\} & R2, R3 \\
P8 & New intent while \texttt{i-45} unresolved & \texttt{rejected} / \code{unresolved\_action} with the pending intent & R4 \\
P9 & Game restarts (session \texttt{s-002}) & \texttt{i-45} detached with \code{effect: unknown}; normal menu restored & R6 \\
P10 & Adapter returns receipt for another ID & \texttt{unknown} / \code{invalid adapter receipt} & R3 \\
\bottomrule
\end{tabularx}
\end{table}

\begin{snippetbox}[Verbatim exchanges from the contract probes (P2, P7, P9)]
\label{lst:probe}
\begin{lstlisting}[language=json]
// P2: fresh intent, completed
{"id": "i-41", "session": "s-001", "status": "completed", "position": 1}
// P7: act() raised after the intent was persisted
{"status": "unknown", "id": "i-45", "reason": "simulated crash after dispatch"}
// ... next observation: "pending": {"id": "i-45", ...}, "actions": [{"id": "agent:continue", ...}],
//     "ongoing": {"id": "i-45", "decision_revision": "1", "action": "advance", "trigger": "awaiting_receipt"}
// P9: the game restarted with session s-002 -> .detached-sandbox.json
{"intent": {"id": "i-45", "session": "s-001", "revision": "1", "action": "advance", ...},
 "reason": "session_changed", "effect": "unknown"}
\end{lstlisting}
\end{snippetbox}

\subsection{Continuous routes}
\label{sec:travel}
Many game actions are routes that consist of several inputs. When an adapter sets \code{travel: true}, each landmark's single-step route candidates are replaced by one \code{travel:"landmark"} candidate, so a single decision can carry the agent to the landmark. The runtime then executes the route \emph{one native step at a time}. Each step is an ordinary intent with ID \code{<parent>:<k>} and is written ahead, deduplicated, and receipted in the same way as a single action. The route is recomputed from a fresh snapshot after every step. Travel stops on arrival or at the first stop condition in \cref{tab:travel}, for example a step that does not complete, a change of goal or situation, a lost route, three steps without progress, or the limit of 32 steps or 4 seconds. The final receipt reports the native steps and actions, the stop reason, and the remaining distance. The plan itself is not persisted. After a crash, only the in-flight step is reconciled and the model decides again, so continuous routes save model decisions while recovery still works at the level of single steps. Tests verify that a door-key level is solved in a handful of decisions, that rain-induced slips are corrected by replanning, and that a changed goal ends travel (\cref{tab:tests}).

\begin{table}[t]
\centering
\caption{\textbf{Stop conditions of a continuous route} (\texttt{travel\_stop} and the travel loop).}
\label{tab:travel}
\small
\begin{tabular}{@{}l l@{}}
\toprule
Stop reason & Trigger \\
\midrule
\code{arrived} & route distance $\le 0$ \\
\code{step\_<status>} & a step's receipt is not \texttt{completed} \\
\code{goal\_changed} & session, goal, goal ID, or viewer differs from the start \\
\code{situation\_changed} & situation key differs from the start \\
\code{action\_pending}, \code{action\_required} & a pending intent appears, or \code{ongoing.requires\_action} \\
\code{route\_lost} & landmark unreachable or first action no longer on the menu \\
\code{no\_progress} & 3 consecutive steps without reducing distance \\
\code{step\_limit}, \code{time\_limit} & 32 native steps, or 4 seconds \\
\bottomrule
\end{tabular}
\end{table}

\subsection{Mid-action control}
In real-time play, actions keep running while the model thinks. While an intent is \texttt{running} and the adapter declares the matching \code{ongoing.id}, the runtime offers in-flight controls instead of new actions. \code{agent:continue} records an explicit decision to maintain the intent. An optional \code{cancel} requests termination and must be confirmed by the game. An optional \code{review} applies an in-flight adjustment, which may be declared as \code{relation: parallel} (compatible with the current activity) or \code{replace} (hand-over of execution mode by the same executor). Each control has its own ID, is deduplicated, and is recorded as an assessment tied to the parent intent. A stable \code{situation.key} lets the adapter signal strategy-relevant changes, which interrupt stale reasoning and are re-checked at submission. \code{ongoing.requires\_action} says the game has paused progress and needs a next step, and \code{blocked\_capabilities} lets the model wait on an explicit resume condition. The design notes document each of these mechanisms in the same format as the principles of \cref{sec:model}. We omit them here, and \cref{sec:runtime} reports their measured effect on latency.

\subsection{Experience hints}
\label{sec:hints}
Learned knowledge enters play through the adapter, and the model's weights are never updated. An adapter registers reviewed JSON files in \code{EXPERIENCE\_FILES} keyed by \code{(game, version)} and implements \code{features(observation)}, which extracts \emph{player-visible} features such as the tile in front. When a version is enabled, each snapshot carries an internal selector. The runtime then matches rules whose \code{when} conditions all hold and places them in \code{facts.prior\_experience}, together with the action, the observed outcome, and the source receipts, before removing the selector. Hints only inform the model and never block or execute actions. To disable hints, the adapter omits the selector, so paired on/off evaluation with the same model is straightforward. A changed frozen file must receive a new version number.

\section{Evidence-Checked Learning}
\label{sec:learning}

\begin{figure}[t]
\centering
\resizebox{\textwidth}{!}{%
\begin{tikzpicture}[font=\sffamily\scriptsize,
  st/.style={draw=#1, fill=#1!7, rounded corners=3pt, align=center, inner sep=3pt, minimum height=1.25cm, text width=2.35cm},
  ar/.style={-{Stealth[length=4pt]}, thick, cngray},
  out/.style={draw=#1, fill=#1!12, rounded corners=8pt, align=center, inner sep=2pt, minimum width=1.7cm, font=\sffamily\scriptsize\bfseries}]
\node[st=cngray] (tr) at (0,0) {\textbf{SQLite trace}\\ prefetched observations, \texttt{game\_schedule} start/end};
\node[st=cnblue] (rt) at (2.95,0) {\textbf{\texttt{read\_trace}}\\ link submission $\to$ basis observation $\to$ receipt; keep unconfirmed};
\node[st=cnorange] (pr) at (5.9,0) {\textbf{Learner proposal}\\ finding \{action, cited receipts\} + \emph{keep} or \emph{compare}};
\node[st=cnblue] (va) at (8.85,0) {\textbf{\texttt{validated\_}}\\\textbf{\texttt{proposal}}\\ cited IDs = completed receipts of that action; forkable start; distinct predictions};
\node[st=cnteal] (ar) at (11.8,0) {\textbf{Two arms}\\ fork the start; run control and candidate through the adapter};
\node[st=cnblue] (cc) at (14.75,0) {\textbf{\texttt{check\_comparison}}\\ same start hash \& public start; sessions; matched completion};
\draw[ar] (tr) -- (rt); \draw[ar] (rt) -- (pr); \draw[ar] (pr) -- (va); \draw[ar] (va) -- (ar); \draw[ar] (ar) -- (cc);
\draw[ar, cnred] (va.south) -- ++(0,-0.45) node[below left, font=\sffamily\tiny, text=cnred, align=right, xshift=4pt]{invalid $\Rightarrow$ error fed\\ back; at most 2 attempts};
\node[out=cngreen] (sup) at (13.2,-2.05) {supported};
\node[out=cnred] (ref) at (14.85,-2.05) {refuted};
\node[out=cngray] (unk) at (16.45,-2.05) {unknown};
\draw[ar] (cc.south) -- ++(0,-0.35) -| (sup.north); \draw[ar] (cc.south) -- (ref.north); \draw[ar] (cc.south) -- ++(0,-0.35) -| (unk.north);
\node[font=\sffamily\tiny, text width=4.6cm, align=left, anchor=north east] at (16.9,-2.55) {\emph{unknown}: start mismatch, session change, unconfirmed or mismatched execution, observation-only arm that executed, measured fact missing};
\node[st=cnorange, text width=3.1cm, minimum height=0.9cm] (cat) at (5.9,-2.15) {own measured cases\\ (catalog: ID + fact only; full case on request)};
\draw[ar, densely dashed, cnorange] (cat) -- (pr);
\draw[ar, densely dashed, cnorange] (sup.west) to[out=180,in=0] node[below, font=\sffamily\tiny, pos=0.4]{measured result} (cat.east);
\end{tikzpicture}}
\caption{\textbf{The evidence-checked learning pipeline.} The learner sees only observations and receipts from the episode, plus, if enabled, a catalog of its \emph{own} previously measured checks, of which it may request one in full. A proposal must cite completion receipts for the action it discusses. To make a causal claim, it must pre-declare a two-arm comparison from a reproducible observation, a top-level fact to measure, and distinct predicted values. The checker returns \emph{supported} or \emph{refuted} only when both arms start from the same state and execution is confirmed, and returns \emph{unknown} in all other cases.}
\label{fig:evidence}
\end{figure}
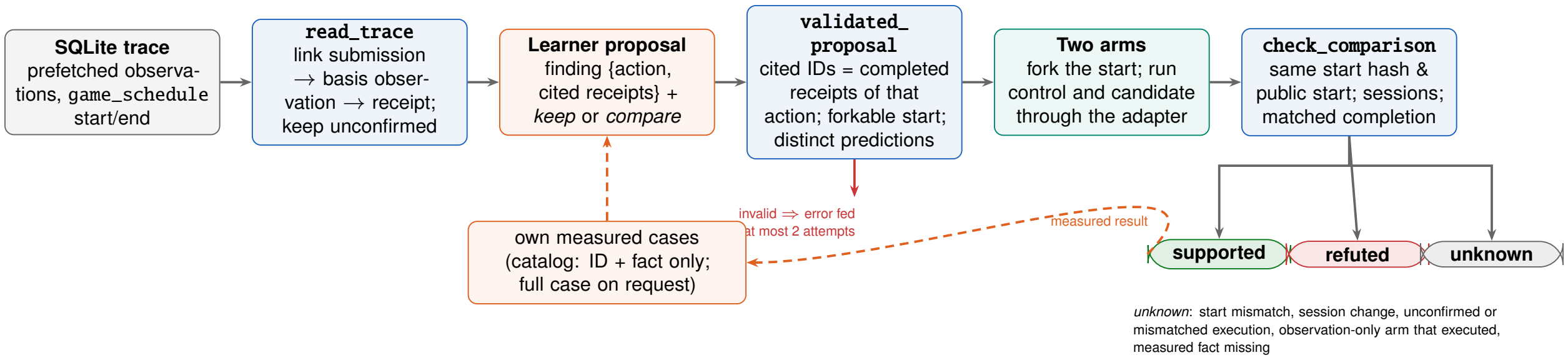

The learning layer turns finished episodes into rules that can guide later episodes. Its main design goal is that \emph{a learned claim should never be stronger than the evidence behind it}. \Cref{fig:evidence} shows the pipeline implemented in \nolinkurl{learning/evidence.py} and \nolinkurl{learning/review.py}.

\subsection{Reading the trace: observations and receipts only}
\code{read\_trace} opens the SQLite trace read-only and scans four event types in sequence order: prefetched observations, round ends, and the start and end of \code{game\_schedule} tool calls. Each submission is linked to the observation that preceded it in the same round and to its receipt. Submissions without a recorded end are kept as \code{unconfirmed\_submissions} rather than dropped. The output contains no model prompts and no reasoning. Following P5, the learner works from what the game confirmed and never sees what the playing model said it intended. As a result, the learner's input can be reproduced from the trace, and a persuasive rationale cannot stand in for evidence.

\subsection{Proposal validation}
A proposal is a JSON object with a \code{finding} (one action and a list of cited receipt IDs) and a \code{decision} of \code{keep} (with a reason) or \code{compare} (with an experiment). \Cref{alg:validate} lists the checks, of which two matter most. First, every cited ID must be a \texttt{completed} receipt for \emph{that} action whose submission had a basis observation, and if such receipts exist the learner must cite at least one. A learner cannot claim an action was taken on the strength of a submission or of a different action's receipt. Second, an experiment must pre-declare its arms and predictions. It needs a forkable observation event, two different actions from that observation's menu (or a \code{null} observation-only control), a top-level fact present in the observation, and \emph{distinct} expected values of that fact for the two arms. A proposal that fails validation is returned to the learner with the specific error, at most twice.

\begin{algorithm}[t]
\caption{\textsc{ValidatedProposal}$(\text{evidence}, \text{proposal}, \text{forkable})$}
\label{alg:validate}
\small
\begin{algorithmic}[1]
\State require \code{finding.action} is a string observed in some menu or receipt of this episode
\State $C \gets \{\kappa.\text{id} : \kappa$ completed, $\kappa.\text{action} = $ \code{finding.action}, basis observation recorded$\}$
\State require cited IDs are unique strings, cited $\subseteq C$, and cited $\neq \emptyset$ if $C \neq \emptyset$
\If{decision = \code{keep}} require a non-empty reason; \Return proposal \EndIf
\State require decision = \code{compare} with a non-empty question
\State require \code{observation\_event} $\in$ forkable; let $o$ be that observation
\State require candidate $\in o.A$, control $\in o.A \cup \{\texttt{null}\}$, candidate $\neq$ control
\State require \code{fact} is a top-level key of $o.F$
\State require \code{prediction} $=\{\text{control}: u, \text{candidate}: v\}$ with $u \neq v$ \Comment{pre-declared, distinct}
\State \Return proposal
\end{algorithmic}
\end{algorithm}

\subsection{Paired comparison and the verdict lattice}
If the proposal asks for a comparison, the harness forks the selected observation twice and executes each arm through the same adapter. The checker then decides (\cref{alg:compare}). Both arms must report the same non-empty \code{initial\_state\_sha256}, and both must start from public state (goal, facts, menu) identical to the selected observation. Each arm's session must be unchanged from before to after. An arm with an action must show a command for that action whose ID matches a \texttt{completed} receipt in the same session and revision, and that receipt must also appear as \code{last\_result} after the arm. An observation-only arm must not have executed anything. Only then are the measured values of the declared fact compared with the predictions: \emph{supported} if both match and \emph{refuted} otherwise.

\begin{algorithm}[t]
\caption{\textsc{CheckComparison}$(\text{test}, o, \text{control}, \text{candidate})$}
\label{alg:compare}
\small
\begin{algorithmic}[1]
\If{start hashes differ or are empty, or either arm's public start $\neq$ public$(o)$} \Return \emph{unknown} (\code{initial\_state\_mismatch}) \EndIf
\For{arm $\in$ \{control, candidate\}}
  \If{arm.before.session empty or arm.after.session $\neq$ arm.before.session} \Return \emph{unknown} (\code{<arm>\_session\_changed}) \EndIf
  \If{arm has an action $a$}
    \State require command.action $= a$, receipt.id $=$ command.id, receipt completed, same session and revision as before,
    \State \hspace{1.2em} and after.last\_result agrees on (id, session, status); \textbf{else} \Return \emph{unknown} (\code{<arm>\_action\_unconfirmed})
  \ElsIf{arm has a command or receipt} \Return \emph{unknown} (\code{<arm>\_observation\_only\_arm\_executed})
  \EndIf
  \If{declared fact $\notin$ arm.after.facts} \Return \emph{unknown} (\code{<arm>\_fact\_unavailable}) \EndIf
  \State measured[arm] $\gets$ arm.after.facts[fact]
\EndFor
\State \Return \emph{supported} if measured $=$ prediction (canonical JSON equality) \textbf{else} \emph{refuted}
\end{algorithmic}
\end{algorithm}

\paragraph{What the verdicts license} \emph{Unknown} carries no positive or negative information and must not be read as failure of the hypothesis. \emph{Supported} means that, from two starts with identical recorded state hashes and identical public state, the two arms produced the distinct predicted values of the declared fact, and that both executions are receipt-confirmed. It does not establish a universal law. Public state and a state hash do not guarantee equal hidden engine state or random-number state (N4), and one pair is one sample of a possibly stochastic outcome. Likewise, \emph{refuted} rests on a single disconfirming pair and does not falsify the rule in general~\citep{popper}. A stochastic rule needs repeated pairs and calibration, which the interface does not yet automate. This is the same distinction as between a unit-level potential-outcome contrast and an average treatment effect~\citep{rubin1974,imbensrubin}. The paired design is the game-agent analogue of common random numbers in simulation~\citep{lawkelton} and of A/B tests with shared assignment~\citep{kohavi2009}.

\begin{table}[t]
\centering
\caption{\textbf{Conditions that yield \emph{unknown}} in \code{check\_comparison}, with the threat each one guards against.}
\label{tab:unknown}
\small
\begin{tabularx}{\textwidth}{@{}l Y@{}}
\toprule
Reason & Guards against \\
\midrule
\code{initial\_state\_mismatch} & comparing arms that did not start from the same recorded state or the selected public state \\
\code{<arm>\_session\_changed} & a restart or a new game between before and after \\
\code{<arm>\_action\_unconfirmed} & a submission without completion; a receipt for another ID, action, session, or revision; a receipt not visible in the after-state \\
\code{<arm>\_observation\_only\_arm\_executed} & a ``do nothing'' control that actually did something \\
\code{<arm>\_fact\_unavailable} & measuring a fact that the after-state does not report \\
\bottomrule
\end{tabularx}
\end{table}

\subsection{Recall of the learner's own measured checks}
Optionally, the learner receives a catalog of its own previously measured checks in the current series, listing only case IDs and the measured fact. It may request exactly one case in full before proposing. Only measured results (\emph{supported} or \emph{refuted}) enter the catalog. The learner can thus remember earlier experiments together with their measured outcomes, and because every lookup is an explicit request, retrieval can be audited. Tests verify that a measured case is served only after the learner requests it, that a different action cannot claim a real receipt, and that submitted or unmatched actions do not verify an effect (\cref{tab:tests}).

\subsection{From receipts to frozen rules: the LavaGap pipeline}
\label{sec:lavagap}
For rule extraction (as opposed to single comparisons), the repository includes a complete offline pipeline on MiniGrid's LavaGap (\nolinkurl{learning/lavagap.py}). It links pre-action visible state, chosen action, and receipt across archived episodes. It forms an action-only hypothesis from failures, then uses successful executions of the same action as counterexamples to narrow the rule's conditions. The rule is frozen as a versioned experience file and retested on held-out seeds with unseen layouts. Run on 12 training episodes, the action-only hypothesis ``\code{forward} causes immediate loss'' meets 154 counterexamples. Conditioning on the visible front tile yields one frozen rule, \code{front\_tile = "\textasciitilde"} $\wedge$ \code{forward} $\Rightarrow$ \code{immediate\_loss}, with two source receipts and no counterexamples. On 53 held-out seeds covering 14 distinct unseen layouts (11 seeds matching the training layout excluded), the frozen rule predicts the native outcome with 47 true positives, 0 false positives, 1,759 true negatives, and 0 false negatives. The action-only rule has 546 false positives (\cref{tab:lavagap}). The adapter's own effect annotation achieves the same score as the frozen rule. The pipeline thus \emph{recovers from receipts what the adapter already knows}. This confirms that the pipeline works, but the rule adds no new knowledge.

\begin{table}[t]
\centering
\caption{\textbf{Held-out prediction of immediate loss on LavaGap} (executed for this report: \texttt{python -m learning.lavagap --show-revision}; 53 held-out seeds, 14 unseen layouts, 1,806 decision points).}
\label{tab:lavagap}
\small
\begin{tabular}{@{}l r r r r l@{}}
\toprule
Predictor & TP & FP & TN & FN & Note \\
\midrule
Frozen experience (\code{front\_tile} = \textasciitilde) & 47 & 0 & 1{,}759 & 0 & learned from 12 training episodes \\
Adapter effect annotation & 47 & 0 & 1{,}759 & 0 & ground truth exposed by the adapter \\
Action-only hypothesis (\code{forward}) & 47 & 546 & 1{,}213 & 0 & before counterexample narrowing \\
\bottomrule
\end{tabular}
\end{table}

\begin{figure}[t]
\centering
\includegraphics[width=\textwidth]{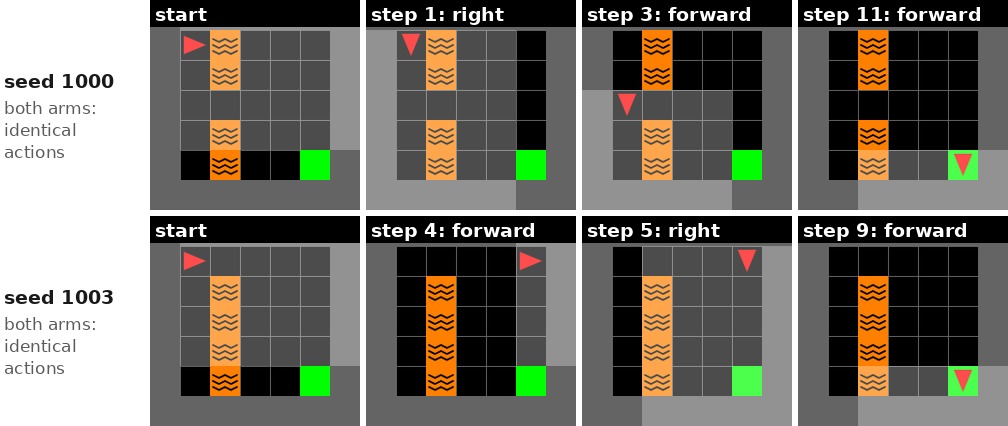}
\caption{\textbf{Paired LavaGap games, re-rendered from the recorded native actions.} On seed 1000 the agent starts facing lava. This is the only kind of state at which the frozen rule matches, and both arms turn right at step 1. On seed 1003 the agent never faces lava, so the hint never appears. In all four seeds both arms take identical actions to the goal (green).}
\label{fig:lavagap-paired}
\end{figure}

\paragraph{Paired evaluation on unseen seeds} The held-out test only measures prediction. Whether the frozen hint changes how the agent plays has to be measured in paired games. On 2026-12-10 we ran the repository's paired-play script (\nolinkurl{benchmarks/paired_play.py}) for the first time. DeepSeek (\code{deepseek-chat}, provider API) played \code{MiniGrid-LavaGapS7-v0} through the full-observation adapter with route candidates. It played four seeds disjoint from the training seeds (1000, 1001, 1003, 1004) twice each: once without experience (\emph{baseline}) and once with the frozen experience file \code{lavagap-v1} enabled (\emph{with hint}). Arm order alternated across seeds (AB, BA, AB, BA), and each episode had a budget of 35 native steps. Both arms won all four games in a mean of 10.0 native steps (\cref{tab:lavagap-paired}). We replayed all eight episodes from their recorded native actions (8/8 positions, rewards, and terminations exact) and compared the arms decision by decision. In every pair both arms chose the same action sequence (\cref{fig:lavagap-paired}).

\begin{table}[t]
\centering
\caption{\textbf{Paired LavaGap evaluation} (2026-12-10; \code{deepseek-chat}; full observation with route candidates; 35-step budget). Outcome and native steps per arm. ``Lava ahead'' = with-hint decisions at which the front tile was lava, the only states at which the rule matches. ``Hint shown'' = decisions at which the observation carried the matched experience. ``Preview'' = baseline decisions at which the adapter's own effect annotation already labeled \code{forward} as ``episode ends in failure''.}
\label{tab:lavagap-paired}
\small
\begin{tabular}{@{}r c c c c c c c@{}}
\toprule
Seed & Order & Baseline & With hint & Same actions & Lava ahead & Hint shown & Preview \\
\midrule
\tabinput{tables/lavagap-paired.tex}
\bottomrule
\end{tabular}
\end{table}

The run shows that the paired path works end to end and that enabling the hint caused no regression. It cannot show a benefit, for two reasons visible in the logs. First, the rule matches only when the front tile is lava. This happened once on seed 1000 (first decision) and once on seed 1001 (third decision), and never on 1003 and 1004, so the with-hint arm saw the hint at 2 of its 40 decisions and was in the baseline's situation at the other 38. Second, the full-observation adapter already annotates each candidate with its one-step effect and offers a safe route to the goal. At both states where the hint appeared, the baseline's \code{forward} candidate already read ``episode ends in failure''. Both arms turned right, and their stated subgoals mention the lava ahead in almost the same words (\cref{app:paired}), so the hint repeated information that the baseline already had. The held-out test showed the same redundancy (the adapter's annotation also scores 47/0/1,759/0), and the paired run shows it again in actual play. A discriminating test needs a configuration in which the rule carries information the agent lacks, for example partial observation without effect annotations, or a task in which the rule's condition arises often. Behavioral gain on LavaGap therefore remains untested. At present, the evidence that learned rules can change outcomes comes from CAIRNFALL (\cref{sec:cairnfall}).

\subsection{From cross-episode learning to recursive self-improvement}
\label{sec:rsi}
The project distinguishes three levels of claim, each with its own evidence requirement. \textbf{Behavioral gain} compares completion rates, deaths, and action costs with and without frozen knowledge, under a fixed model, prompt, and budget, with repetitions reported. \textbf{Rules and skills} propose reusable actions with preconditions and stop conditions from repeated positive and negative examples. They are first run in shadow mode, which records firings without acting, and are then checked for regressions on held-out levels and historical replays. \textbf{Recursive gain} compares a fixed extractor with one that revises its own proposal or selection method from the previous round's results. It uses fresh held-out tasks across rounds and records each version's provenance, budget, gains, and regressions, enabling a version only after evaluation and keeping a rollback. At the pinned commit, the evidence-checked interface and the LavaGap pipeline address the first two levels at small scale. The first paired LavaGap run tests the first level, but both arms are at ceiling. CAIRNFALL (\cref{sec:cairnfall}) demonstrates an end-to-end rule-learning campaign. No experiment yet addresses the third level. We state this explicitly because recursive self-improvement appears in the project's name and is its long-term goal, but it is not yet a result.

\section{Case Study: Learning a Real-Time Boss Ladder from Empty Knowledge}
\label{sec:cairnfall}

\subsection{Setting}
CAIRNFALL is an original real-time action game built on the Godot 4.7 engine. Its boss ladder has ten bosses (Morok, Vosk, Ghaer, Korvath, Selene, Thalos, Nirrak, Umbra, Kaelum, Zheryx), played solo as the Warden class at the Wayfarer tier and 0.75 speed. The experiment asks whether a learning layer that starts with \emph{no} knowledge can make the GameAgent win this unfamiliar real-time game using only its own games and experiments~\citep{cairnfallparity}. The game is played through the framework's adapter and runtime, unchanged. Two models take part. The \textbf{learner} is GPT-6.2 Astra at high reasoning effort. It reads excerpts of the game source and writes the game interface, per-tick control rules, and the GameAgent's hints. It also runs experiments and decides when to advance a level and when to freeze. The \textbf{GameAgent} is DeepSeek Flash, playing each game in real time through the adapter at about one decision every two seconds.

\paragraph{What the learner can change} The harness supplies generic machinery, and the learner writes everything specific to CAIRNFALL.
(i) A \emph{binding} (\texttt{experiment\_binding.gd}) defines what the GameAgent observes and which actions it can take. Each binding must compile, pass a native probe game, and pass a contract check that requires all fields to be present and forbids file access and changes to damage or health.
(ii) \emph{Per-tick rules} in a small rule language are evaluated by the host every game tick. Conditions may use any snapshot field, a whitelist of math functions, and \code{for\_each} over arrays such as hazards. Rules drive four channels: move, dodge, aim, and offense. Offense (attack, counter, skills) takes effect only while the GameAgent holds a \emph{reservation} (\code{reserve\_30} or \code{reserve\_90}), so the GameAgent decides whether to fight and the rules decide when to strike. This structure is similar to a shield on a learned policy~\citep{shielding}.
(iii) Up to six lines of \emph{guidance}, plus hint rules whose recommended action appears in the GameAgent's observation when their condition holds.
(iv) \emph{Paired replay trials}: the learner picks a finished game and a window of up to 900 ticks. Two branches replay the recorded inputs to the window start and then continue with the current and the candidate rules. Each trial takes about five seconds at a fixed 60 fps. Player damage replays exactly, while boss HP can differ by one to four basic hits because of the engine's hit detection, and the trial results report this.

\paragraph{Budgets and isolation} Training is limited to 90 games, 260 trials, 8 binding revisions, and 16 games per level. Training runs under a macOS sandbox profile that restricts reads to the checkout and a read-only copy of the original game. A pre-launch probe checks that each denied file is unreadable and records the profile and probe results as evidence. The learner, an API model, sees only the packets sent by the harness, which contain the fixed task text and the native receipts from its own games. Keys are passed only to child processes and never written to run folders.

\paragraph{Learned versus designed} \Cref{tab:cf-designed} separates what the learner produced from what people designed. The reservation gate and the per-tick rule engine encode the idea that a model deciding every two seconds is too slow to dodge. This idea did not come from the learner, which found and used the tools built for it. In the trained system the GameAgent mostly renews \code{reserve\_90}, and the learner's rules do the moment-to-moment play. The result should therefore be read as ``the learner wrote a winning controller that the GameAgent gates''. It does not show that the GameAgent's own judgment improved.

\begin{table}[t]
\centering
\caption{\textbf{What the learner produced and what people designed} in the CAIRNFALL experiment.}
\label{tab:cf-designed}
\small
\begin{tabularx}{\textwidth}{@{}l Y@{}}
\toprule
Origin & Components \\
\midrule
Learned from empty & the binding (none revised in this run), every control rule, hint, and guidance line; the choice of trials; when to advance a level; when to freeze. The rule-language description contains no example rules and names no boss moves. \\
Designed by people & the framework, the per-tick rule engine, the reservation gate on offense, the paired replay trials, budgets, the sandbox. These came from an earlier version in which the learner could only tune five parameters and lost every game, and from an earlier hand-built controller (``GameAgent reserves, an executor strikes''). \\
GameAgent's share & renewing offense reservations (97.0\% of its commands in acceptance), occasional direct moves and skills. \\
\bottomrule
\end{tabularx}
\end{table}

\subsection{Protocol: freeze, commit, accept, reveal}
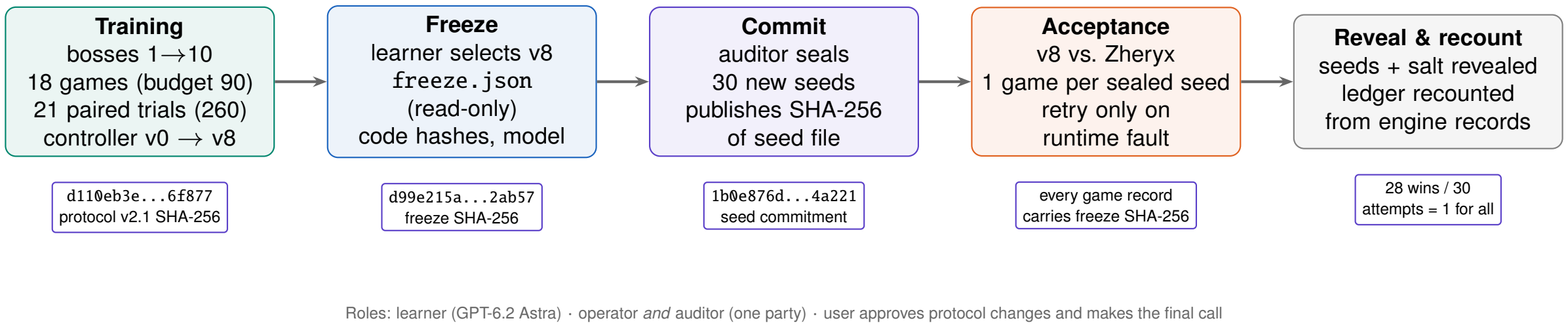
\begin{figure}[t]
\centering
\begin{tikzpicture}[font=\sffamily\scriptsize,
  ph/.style={draw=#1, fill=#1!8, rounded corners=3pt, align=center, inner sep=3pt, minimum height=1.35cm, text width=2.5cm},
  ar/.style={-{Stealth[length=4pt]}, thick, cngray},
  hash/.style={draw=cnviolet, fill=white, font=\sffamily\tiny, inner sep=2pt, rounded corners=1pt, align=center}]
\node[ph=cnteal] (tr) at (0,0) {\textbf{Training}\\ bosses 1$\to$10\\ 18 games (budget 90)\\ 21 paired trials (260)\\ controller v0 $\to$ v8};
\node[ph=cnblue] (fz) at (3.25,0) {\textbf{Freeze}\\ learner selects v8\\ \texttt{freeze.json} (read-only)\\ code hashes, model};
\node[ph=cnviolet] (cm) at (6.5,0) {\textbf{Commit}\\ auditor seals 30 new seeds\\ publishes SHA-256\\ of seed file};
\node[ph=cnorange] (ac) at (9.75,0) {\textbf{Acceptance}\\ v8 vs.\ Zheryx\\ 1 game per sealed seed\\ retry only on runtime fault};
\node[ph=gray] (rv) at (13.0,0) {\textbf{Reveal \& recount}\\ seeds + salt revealed\\ ledger recounted\\ from engine records};
\draw[ar] (tr) -- (fz); \draw[ar] (fz) -- (cm); \draw[ar] (cm) -- (ac); \draw[ar] (ac) -- (rv);
\node[hash, below=0.25cm of fz] (h1) {\texttt{d99e215a\ldots2ab57}\\ freeze SHA-256};
\node[hash, below=0.25cm of cm] (h2) {\texttt{1b0e876d\ldots4a221}\\ seed commitment};
\node[hash, below=0.25cm of tr] (h0) {\texttt{d110eb3e\ldots6f877}\\ protocol v2.1 SHA-256};
\node[hash, below=0.25cm of ac] (h3) {every game record\\ carries freeze SHA-256};
\node[hash, below=0.25cm of rv] (h4) {28 wins / 30\\ attempts = 1 for all};
\node[font=\sffamily\tiny, text=cngray, align=center] at (6.5,-2.35) {Roles: learner (GPT-6.2 Astra) $\cdot$ operator \emph{and} auditor (one party) $\cdot$ user approves protocol changes and makes the final call};
\end{tikzpicture}
\caption{\textbf{CAIRNFALL parity-v2 protocol.} The ordering freeze $\to$ commit $\to$ accept $\to$ reveal, together with the published hashes (purple), lets a third party check that the controller and the seeds were fixed before any acceptance outcome was known. The hashes make later changes to the committed files detectable, but they cannot replace independent personnel or a concurrent comparator.}
\label{fig:cf-protocol}
\end{figure}

The run followed acceptance protocol v2.1 (\cref{fig:cf-protocol}). After training, the learner froze one version it had actually played. The trainer wrote \texttt{freeze.json} as a read-only file containing the controller text, binding build, code hashes, model, and reasoning effort, together with its SHA-256. An auditor then generated 30 new acceptance seeds, disjoint from all training seeds and from the seeds used in a historical evaluation, and published the SHA-256 of the seed file \emph{after} the freeze and \emph{before} the first acceptance game. The frozen controller played each sealed seed once against the final boss, Zheryx, and the seed file was revealed after acceptance ended. Each seed allowed one retry after a runtime failure, and a second failure would have counted as a loss. The pass bar was 20 of 30. The protocol records its own version history. Version 2.1 was adopted after the freeze and before any acceptance game, when it turned out that the historical reference controller had been evaluated on a modified duel build of the game that could not be re-run on the original. The concurrent comparator arm was therefore dropped, the bar was fixed to that controller's historical 30/30 minus a 10-game margin, and a new seed set was sealed because the previously committed seeds had been revealed.

\subsection{Training dynamics}
\begin{figure}[t]
\centering
\includegraphics[width=\textwidth]{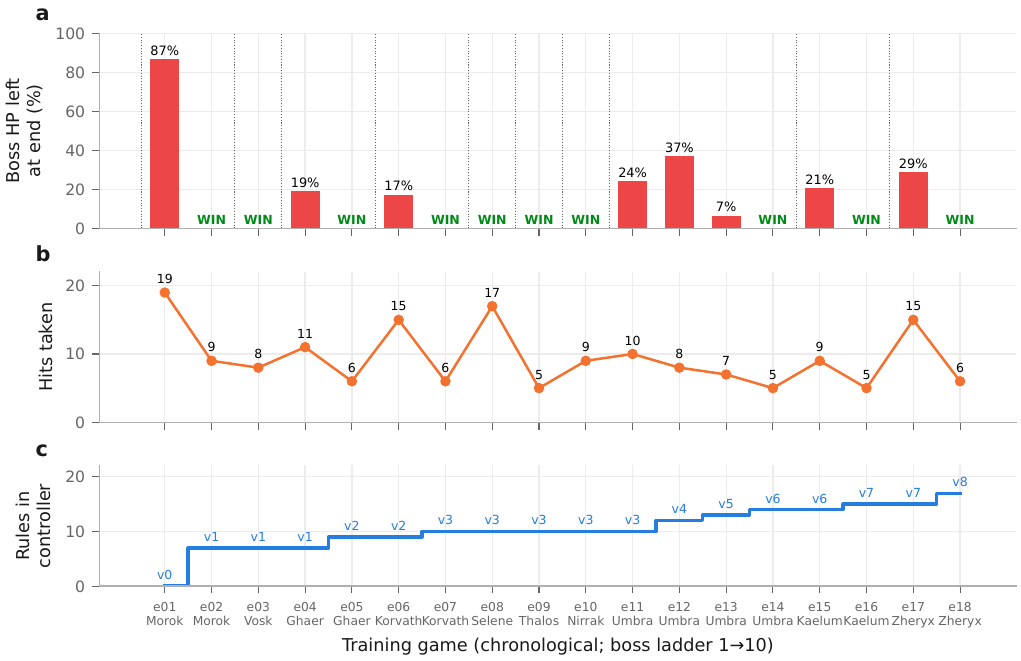}
\caption{\textbf{Training trajectory of the CAIRNFALL learner.} \textbf{(a)} Boss HP remaining at the end of each training game (red: loss; ``WIN'': boss defeated). Dotted lines separate bosses. \textbf{(b)} Hits taken by the player. \textbf{(c)} Number of rules in the controller used for the game, with version labels. Each loss is followed by paired trials, a revised controller, and a same-seed rematch.}
\label{fig:cf-training}
\end{figure}

\Cref{fig:cf-training} and \cref{tab:cf-train} (\cref{app:cf}) show the 18 training games. The learner advanced through all ten bosses with 18 of its 90-game budget, 21 of 260 paired trials, and no binding revisions. The controller grew from v0 (empty) to v8, with rule counts $0 \to 7 \to 9 \to 10 \to 12 \to 13 \to 14 \to 15 \to 17$. Four bosses were won on the first attempt (Vosk, Selene, Thalos, Nirrak), and six were lost at least once before being won. Umbra was the hardest boss and took four games and three controller revisions (v3 $\to$ v6) before the first win. Every loss was followed by at least one paired trial, a new controller version, and a same-seed rematch. Five of the six bosses that caused a loss were beaten in the first rematch, and Umbra needed three rematches. The wins against the last three bosses (Umbra, Kaelum, Zheryx) took only 5--6 hits.

\subsection{Paired trials: the learner's evidence}
\begin{figure}[t]
\centering
\includegraphics[width=\textwidth]{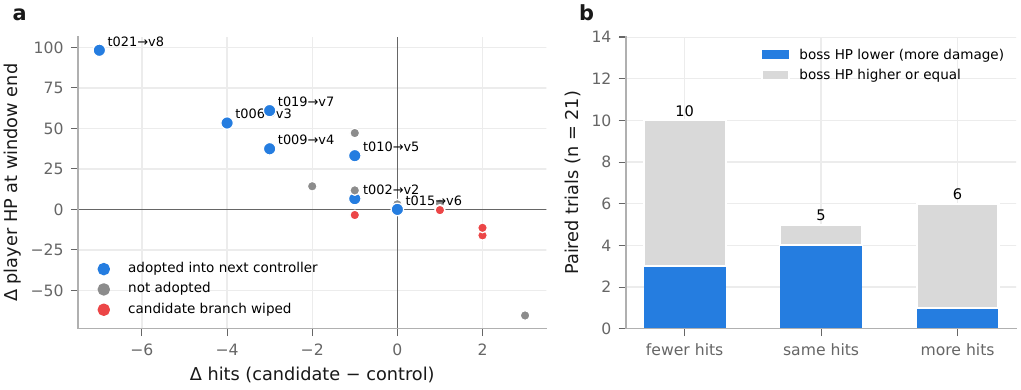}
\caption{\textbf{The 21 paired replay trials.} \textbf{(a)} Change in hits taken and in player HP at the end of the trial window, candidate minus control. Blue points were adopted into the next controller (labels give the trial and the resulting version), and red points are candidates that wiped. \textbf{(b)} Trials by hit change, split by whether the boss ended with less HP (more damage dealt). Adopted candidates cluster in the ``fewer hits'' region, while damage gains are rarer and smaller.}
\label{fig:cf-trials}
\end{figure}

\Cref{fig:cf-trials} summarizes the 21 trials (\cref{tab:cf-trials} in \cref{app:cf}). Ten candidates took fewer hits than the control in the same window, five the same number, and six more. Six candidate branches wiped within the window. The learner adopted seven candidates into the next controller. All seven took no more hits than their controls, but only four left the boss with less HP. The learner's written rationales reflect this distinction. They claim damage avoidance but repeatedly decline to claim increased damage, and every adoption was followed by a same-seed full-game check. \Cref{box:rationales} quotes three rationales; all are in \cref{app:rationales}.

\begin{snippetbox}[Learner reasoning excerpts (translated from the original Chinese; numbers and IDs unchanged)]
\label{box:rationales}
\textbf{v2.} \emph{``In t002 the control branch died at tick 7453; in the candidate branch the leave-circle rule fired for 331 ticks, took 1 fewer hit, and lived to tick 7718 with 6.637 HP, without a kill. Adopt this movement change. The two branches survived for different durations, so the boss-HP difference of 638.852 cannot be read as increased damage.''}\\[2pt]
\textbf{v5.} \emph{``The candidate started leaving 95 ticks earlier, took 1 fewer hit, and kept 33.171 HP. The 82.75 lower boss HP is within replay noise; only damage avoidance in this window is confirmed, a full-game kill is not yet verified.''}\\[2pt]
\textbf{Freeze.} \emph{``Against Zheryx with the same seed, v7 took 15 hits and died with 28.7\% boss HP left; v8 took only 6 hits, and the player completed the kill \ldots\ t021 supports damage avoidance but does not confirm increased damage.''}
\end{snippetbox}

\subsection{Anatomy of the frozen controller}
\begin{figure}[t]
\centering
\includegraphics[width=\textwidth]{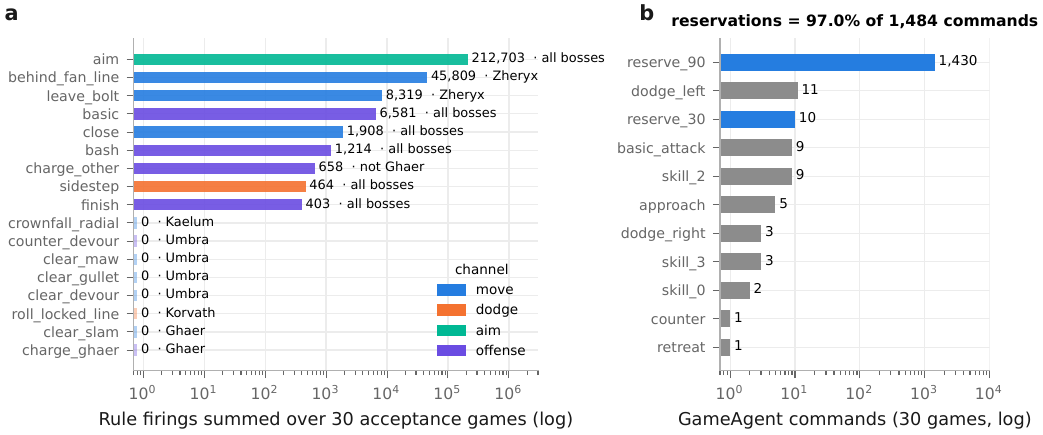}
\caption{\textbf{The frozen controller v8 in acceptance.} \textbf{(a)} Firings of each of the 17 rules summed over the 30 sealed-seed games (log scale), colored by channel and annotated with the boss each rule targets. Eight boss-specific rules for earlier bosses never fire against Zheryx. \textbf{(b)} The GameAgent's commands, most of which are reservations (1,440 of 1,484).}
\label{fig:cf-controller}
\end{figure}

The frozen controller v8 has 17 rules, one hint (``renew \code{reserve\_90} when the reservation lapses''), and one guidance line (``keep renewing \code{reserve\_90}; leave movement to the rules''). By channel, eight rules move the player (radial or behind-the-caster exits from specific hazards, and closing in to attack range), two dodge, one aims at the boss every tick, and six trigger offense (basic attack, three skills, a counter). Ten rules are boss-specific. \Cref{fig:cf-controller} shows their firing counts summed over the 30 acceptance games. Only the nine rules that apply to Zheryx or to all bosses ever fired. The eight rules written for earlier bosses (Umbra's four, Ghaer's two, and Korvath's and Kaelum's one each) never fired, because their conditions name other bosses. The controller is therefore closer to a library of boss-specific counters with a generic core, and the acceptance result only tests the part relevant to Zheryx. The GameAgent issued 1,484 commands in 30 games (49.5 per game), 97.0\% of them reservations. The full controller listing is in \cref{app:controller}.

\subsection{Sealed-seed acceptance}
\begin{figure}[t]
\centering
\includegraphics[width=\textwidth]{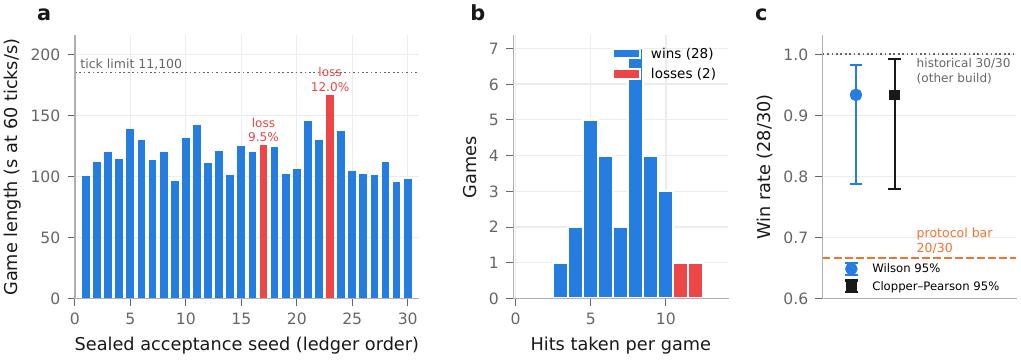}
\caption{\textbf{Sealed-seed acceptance of the frozen controller.} \textbf{(a)} Game length for each of the 30 sealed seeds (blue: win; red: loss, labelled with the boss's remaining HP). \textbf{(b)} Hits taken per game. \textbf{(c)} Win rate with Wilson and Clopper--Pearson 95\% intervals, against the protocol's bar (20/30) and the historical 30/30 of a reference controller evaluated on a different, modified build. The two cannot be compared as a non-inferiority test.}
\label{fig:cf-acceptance}
\end{figure}

\Cref{fig:cf-acceptance} and \cref{tab:cf-acc} summarize acceptance. The frozen controller won 28 of 30 games (93.3\%; Wilson 95\% interval $[0.787, 0.982]$; Clopper--Pearson $[0.779, 0.992]$), above the protocol's 20/30 bar. Both losses were close, with the boss at 9.5\% and 12.0\% of its health. Winning games lasted 6,970 ticks on average (about 116 s at 60 ticks per second) and ended with 76.4 player HP. The controller took 7.3 hits per game on average (7.0 in wins). All 30 games completed on the first attempt, no game reached the tick limit of 11,100, and no rule raised an error. We could not recompute the side metric ``decision-to-input p95 latency'', which needs GameAgent worker traces that are not in the repository.

\begin{table}[t]
\centering
\caption{\textbf{Acceptance summary and checks} (recomputed for this report from the published files at commit \texttt{100e0b9}).}
\label{tab:cf-acc}
\small
\begin{tabularx}{\textwidth}{@{}Y l c@{}}
\toprule
Check / quantity & Value & Status \\
\midrule
SHA-256 of \nolinkurl{freeze/freeze.json} = \texttt{freeze.sha256} & \texttt{d99e215a\ldots2ab57} & \cmark \\
SHA-256 of \texttt{protocol.md} = \code{protocol\_sha256} in lock file & \texttt{d110eb3e\ldots6f877} & \cmark \\
SHA-256 of revealed seed file = \code{round1\_commitment} & \texttt{1b0e876d\ldots4a221} & \cmark \\
Acceptance seeds: count / unique / overlap with training seeds / overlap with 125601--125630 & 30 / 30 / 0 / 0 & \cmark \\
Ledger seed set = revealed seed set & equal & \cmark \\
Game records carrying the freeze SHA-256; controller version & 30 / 30; v8 & \cmark \\
Wins (recounted) / attempts & 28 / all 1 & \cmark \\
Win rate, Wilson 95\% / Clopper--Pearson 95\% & $[0.787, 0.982]$ / $[0.779, 0.992]$ & -- \\
Losses: boss HP left & 9.5\%, 12.0\% & -- \\
Mean hits per game (all / wins); mean commands per game & 7.3 / 7.0; 49.5 & -- \\
Games hitting the 11,100-tick limit; rule errors & 0; 0 & -- \\
Decision-to-input p95 latency & not recomputable (worker traces not published) & \xmark \\
\bottomrule
\end{tabularx}
\end{table}

\subsection{How to read the result}
\label{sec:cf-reading}
\finding{\textbf{A learner restricted to receipt-backed evidence and paired trials wrote a controller that wins an unfamiliar real-time boss fight on sealed seeds.} Starting from empty knowledge, it used 20\% of its game budget and 8\% of its trial budget. Its frozen controller won 28/30, and the freeze, protocol, and seed commitments all match.}

\begin{cautionbox}[What this result does not show.]
\begin{itemize}[leftmargin=1.1em]
  \item \textbf{No comparator.} Acceptance ran a single candidate. The concurrent joint-controller arm was dropped in v2.1, and the historical 30/30 was obtained on a modified build (different boss HP, damage rules, and warnings). The 20/30 bar is an operational threshold and should not be read as a statistical non-inferiority test.
  \item \textbf{Information access.} The learner could read game source excerpts and was allowed to train on the acceptance boss (two Zheryx training games). Acceptance therefore used new seeds of an encounter the learner had practiced.
  \item \textbf{Designed scaffolding.} The per-tick rule engine and the reservation gate were designed by people after an earlier, parameter-only learner lost every game. The result shows that the learner can use these tools. It does not show that the learner could have designed them.
  \item \textbf{One party.} Operator and auditor were the same party (an AI assistant) for this run, with the user approving protocol changes. Hashes make later changes to the files detectable, but they do not replace independent personnel.
  \item \textbf{Different clock.} Acceptance ran whole games on a continuous clock at 0.75 speed. Other CAIRNFALL experiment paths, such as bounded investigation, pause the simulation between requests. Results from the two paths should not be mixed.
  \item \textbf{What is not verified here.} We did not re-run the game, authenticate the game build or the model services, or verify the per-game input archives published as a release asset.
\end{itemize}
\end{cautionbox}

\section{Offline Verification and the Reproducibility Ladder}
\label{sec:offline}

\subsection{Three levels of reproducibility}
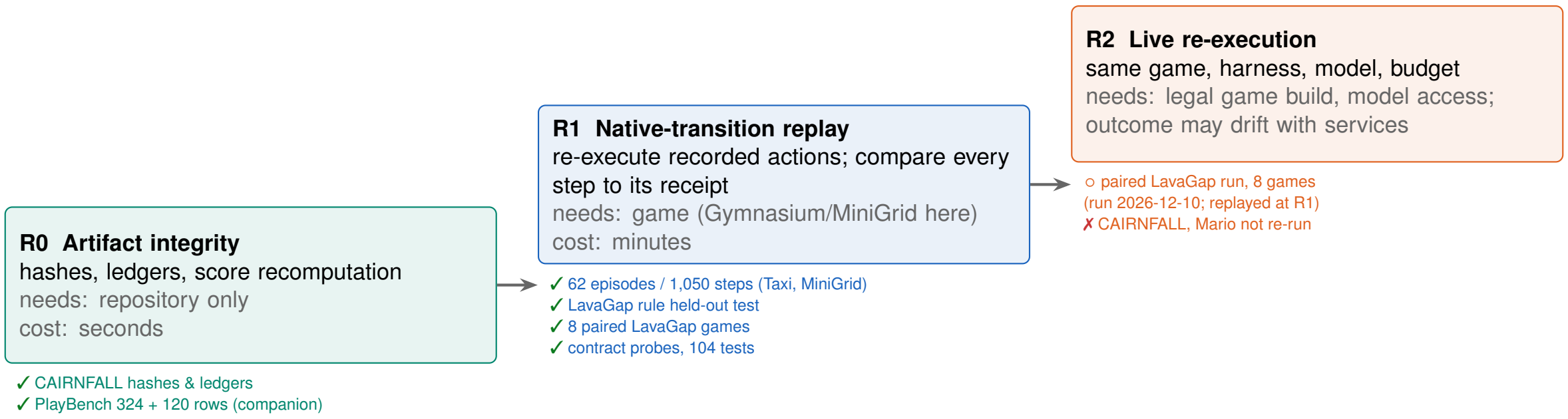
\begin{figure}[t]
\centering
\begin{tikzpicture}[font=\sffamily\scriptsize,
  step/.style={draw=#1, fill=#1!9, rounded corners=2pt, align=left, inner sep=4pt, text width=4.6cm, minimum height=1.55cm}]
\node[step=cnteal] (r0) at (0,0) {\textbf{R0 \;Artifact integrity}\\ hashes, ledgers, score recomputation\\ \textcolor{cngray}{needs: repository only}\\ \textcolor{cngray}{cost: seconds}};
\node[step=cnblue] (r1) at (5.3,1.0) {\textbf{R1 \;Native-transition replay}\\ re-execute recorded actions; compare every step to its receipt\\ \textcolor{cngray}{needs: game (Gymnasium/MiniGrid here)}\\ \textcolor{cngray}{cost: minutes}};
\node[step=cnorange] (r2) at (10.6,2.0) {\textbf{R2 \;Live re-execution}\\ same game, harness, model, budget\\ \textcolor{cngray}{needs: legal game build, model access;}\\ \textcolor{cngray}{outcome may drift with services}};
\draw[-{Stealth[length=5pt]}, thick, cngray] (r0.east) -- (r1.west |- r0.east);
\draw[-{Stealth[length=5pt]}, thick, cngray] (r1.east) -- (r2.west |- r1.east);
\node[font=\sffamily\tiny, text=cnteal, align=left, anchor=north west] at (r0.south west) {\cmark\ CAIRNFALL hashes \& ledgers\\ \cmark\ PlayBench 324 + 120 rows (companion)};
\node[font=\sffamily\tiny, text=cnblue, align=left, anchor=north west] at (r1.south west) {\cmark\ 62 episodes / 1,050 steps (Taxi, MiniGrid)\\ \cmark\ LavaGap rule held-out test\\ \cmark\ 8 paired LavaGap games\\ \cmark\ contract probes, 104 tests};
\node[font=\sffamily\tiny, text=cnorange, align=left, anchor=north west] at (r2.south west) {\pmark\ paired LavaGap run, 8 games\\ (run 2026-12-10; replayed at R1)\\ \xmark\ CAIRNFALL, Mario not re-run};
\end{tikzpicture}
\caption{\textbf{Reproducibility ladder.} Each level adds a dependency and verifies more. Check marks give what this report executed at each level. The paired LavaGap evaluation, which we ran live on 2026-12-10, is the only R2 entry, and we also replayed it at R1.}
\label{fig:ladder}
\end{figure}

``Reproducible'' means different things for a game agent. Recomputing a win count from a ledger is not the same as replaying the game's transitions, and neither reproduces the model's stochastic decisions. We distinguish three levels (\cref{fig:ladder}). \textbf{R0, artifact integrity}: files hash to their published commitments, ledgers recount, and scores recompute from rows. It requires no game and no model. \textbf{R1, native-transition replay}: recorded native actions are re-executed in the game from the recorded seed, and every transition is compared with its recorded receipt. It requires the game, but no model. \textbf{R2, live re-execution}: the game is run again with the same model, harness, and configuration. It requires a legally obtained game, access to the same model services, and tolerance for provider drift~\citep{chatgptdrift}. Each level includes the checks of the levels below it, and a lower level cannot replace a higher one. \Cref{tab:ladder} assigns every quantitative claim in this report to the highest level we actually executed.

\begin{table}[t]
\centering
\caption{\textbf{Claims and the reproducibility level actually executed for this report.} ``Repository statement'' marks claims we read from documentation without executing anything. ``Statement only'' marks a run whose logs are not yet public.}
\label{tab:ladder}
\small
\begin{tabularx}{\textwidth}{@{}Y l l@{}}
\toprule
Claim & Evidence & Level executed \\
\midrule
Runtime enforces R1--R6 on the sandbox adapter & contract probes P1--P10 (\cref{tab:probes}) & R1 (model-free) \\
Test suite passes (94 Python, 10 Node) & local run, Linux, Python 3.13, Node 22 & R1 (model-free) \\
62 archived episodes replay exactly & \nolinkurl{benchmarks/replay.py} & R1 \\
Receipt-derived LavaGap rule: 47/0/1,759/0 on 53 unseen seeds & \texttt{learning.lavagap} & R1 \\
Paired LavaGap play: 4/4 \vs 4/4 wins, identical actions & \nolinkurl{benchmarks/paired_play.py} & R2, R1 \\
CAIRNFALL freeze, protocol, seed commitments & SHA-256 recomputation & R0 \\
CAIRNFALL 28/30, attempts, seed disjointness & ledger recount & R0 \\
CAIRNFALL training trajectory and trials & ledger (\texttt{v2-state.json}) & R0 \\
Decision-probe outcomes & archived JSON summary & R0 \\
Runtime latency measurements & \nolinkurl{docs/runtime-latency.md} & repository statement \\
Six commercial showcases & recordings and control-layer links & repository statement \\
GTA VI run through the contract, 15.16 h, no intervention & segment manifest, 7 screenshots & statement only \\
\bottomrule
\end{tabularx}
\end{table}

\subsection{Native-transition replay of the archive}
\begin{figure}[t]
\centering
\includegraphics[width=\textwidth]{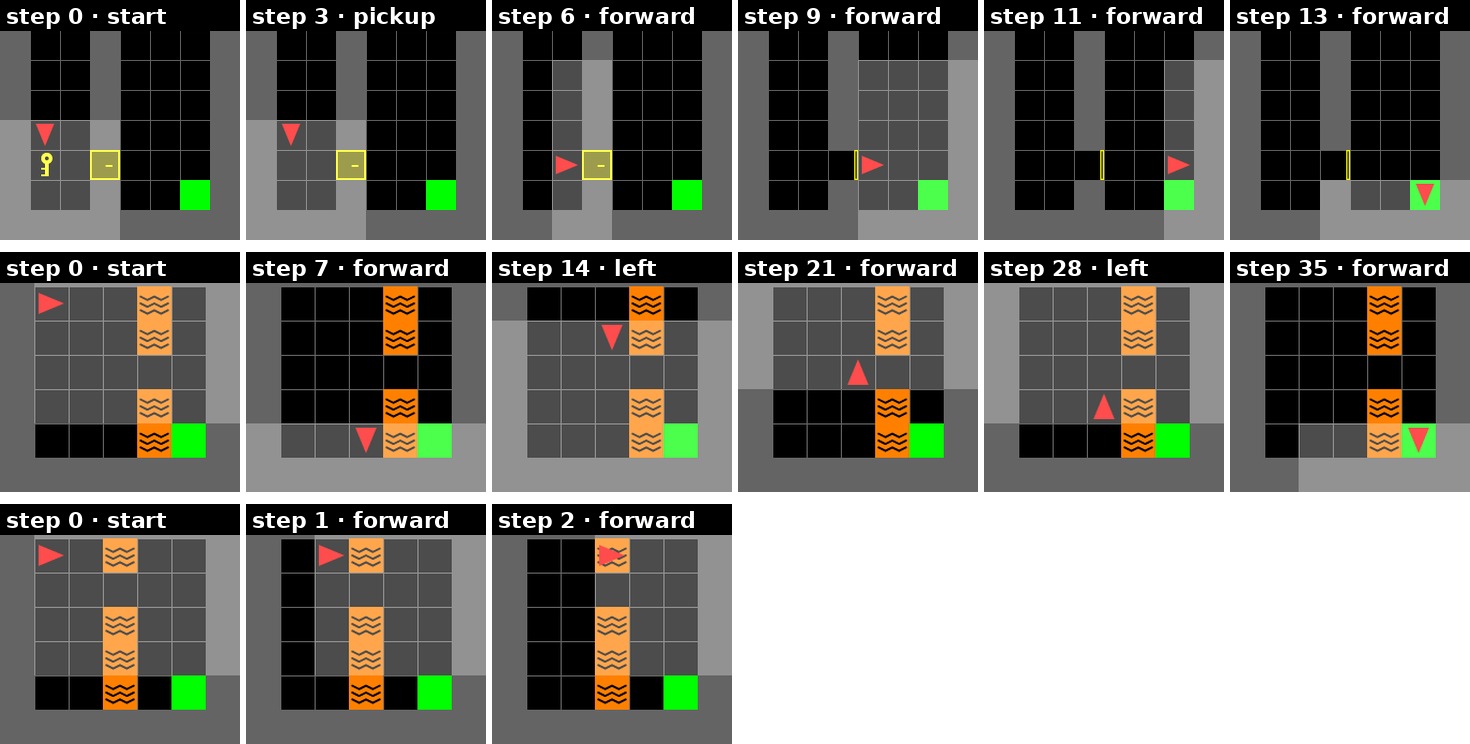}
\caption{\textbf{Frames re-rendered from native replay.} Top: \nolinkurl{final/new6} (DoorKey 8$\times$8, 13 steps, win): pick up key, open door, reach goal. Middle: \nolinkurl{effects/lava26} (LavaGap S7, 35 steps, win). Bottom: \nolinkurl{holdout/lava24} (LavaGap S7, 2 steps, loss): the second \code{forward} enters lava. Each frame was produced for this report by re-executing the archived native actions from the recorded seed; the replay checker confirms that every step matches its receipt.}
\label{fig:replay-frames}
\end{figure}

\begin{figure}[t]
\centering
\includegraphics[width=\textwidth]{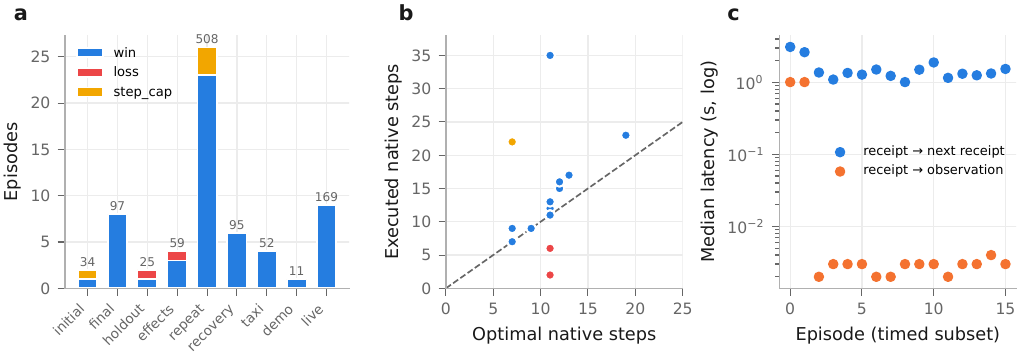}
\caption{\textbf{The archived replay set.} \textbf{(a)} Episodes by archive group and outcome; numbers above bars are native steps per group (1,050 in total). \textbf{(b)} Executed against optimal native steps for the 16 episodes with a reference optimum (blue: win; red: loss; yellow: step cap). \textbf{(c)} Median receipt-to-next-receipt and receipt-to-observation latencies for the timed subset. The two earliest runs show about 1 s from receipt to observation; later runs about 3 ms.}
\label{fig:archive}
\end{figure}

The repository archives 62 episodes with their native actions: 53 MiniGrid episodes across eight environments (DoorKey 5$\times$5, 6$\times$6, and 8$\times$8; LavaGap S7; LavaCrossing S9N2; MultiRoom N4-S5; Dynamic-Obstacles 6$\times$6; UnlockPickup) and 9 Taxi-v4 episodes, including rainy and fickle-passenger variants. In total they contain 1,050 native steps and 1,096 model requests. \nolinkurl{benchmarks/replay.py} resets each environment with the recorded seed and settings and re-executes every recorded action. For Taxi it compares each step's reward, termination, truncation, and encoded state. For MiniGrid it compares reward, termination, truncation, the full map rows, position, facing, and inventory, as decoded by the repository's own adapter. It then checks the episode's terminal classification (win, loss, truncation, step cap) and, where recorded, the cumulative reward. We ran it on Linux with Python 3.13 (the project's CI uses 3.12) and obtained \texttt{Verified 62 episodes, 1050 native steps.} \Cref{fig:replay-frames} shows frames rendered from the replay itself, and \cref{fig:archive} summarizes the archive. The outcomes are 56 wins, 4 step-cap terminations, and 2 losses. Among the 16 episodes with a reference optimum, winning episodes used a median of 1.18 times the optimal number of native steps. The archive also records receipt timing. In the two earliest runs, a completed action reached the next observation after a median of 1.0 s. In all later runs it did so after 2--4 ms, consistent with the runtime's change to wake the observer immediately on completion. The time between consecutive receipts, which is dominated by model latency, stayed at 1.0--3.1 s.

\subsection{Decision probes: where play goes wrong}
\begin{figure}[t]
\centering
\includegraphics[width=\textwidth]{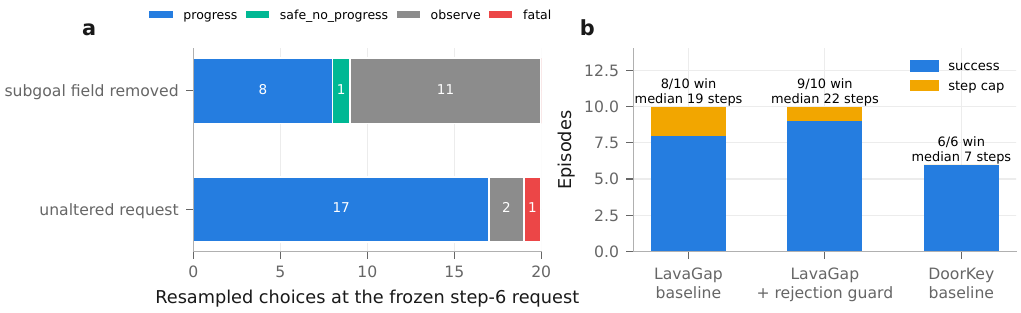}
\caption{\textbf{Decision probes from the archive} (summaries recomputed from \nolinkurl{benchmarks/data/decision-probes.json}). \textbf{(a)} Twenty resamples of the original step-6 request at a lava checkpoint, unaltered or with only the optional subgoal field removed from the tool schema. \textbf{(b)} Natural episodes: LavaGap with and without an adapter-side rejection guard, and DoorKey. The guard never triggered, so the one-episode difference is not a guard effect.}
\label{fig:probes}
\end{figure}

The archive also holds a controlled probe study on LavaGap S7 and DoorKey 5$\times$5 with DeepSeek Flash (thinking disabled). The study used fresh sessions, fixed game seeds, blocks shuffled within, and the native outcome of every chosen action and every blocked alternative replayed. Ten vanilla LavaGap episodes, ten with a \emph{rejection guard} (an adapter-side rejection with feedback only when the native \code{forward} would enter lava), and six vanilla DoorKey episodes were run under fixed step and request budgets (\cref{fig:probes}). The baseline won 8/10 (median 19 steps), the guarded version 9/10 (median 22), and DoorKey 6/6 (median 7). No episode in any group selected a losing action, so the guard never fired. The one-episode advantage of the guarded version therefore cannot be attributed to the guard, and the receipt-level records make this easy to see. Fourteen of the 20 full LavaGap episodes made their first distance-increasing move at the same junction. There they moved \code{forward} where the optimal move was a left turn, which lengthened the shortest safe path from 8 to 11 moves; 11 of those 14 episodes still won. The study then resampled the original request at a fatal checkpoint (step 6, where \code{forward} is fatal) 20 times unaltered: 17 progress, 2 observe-only, and 1 fatal choice. Twenty more resamples removed only the optional \code{subgoal} field from the tool schema: 8 progress, 1 safe-no-progress, 11 observe-only, and 0 fatal. A schema detail that changes no game semantics shifted the model from acting to observing. Harness design should therefore be treated as part of the experimental condition in any comparison~\citep{modular}.

\subsection{Test suite}
The repository's tests are model-free and exercise the contract, the learning checks, scoring, and adapters. We ran all 94 Python tests and all 10 Node test files at the pinned commit. All passed once the Node runtime dependencies were installed with \texttt{npm ci}. Before that, the twelve tests that start the Node tool worker failed for lack of dependencies, as the README's setup order implies. \Cref{tab:tests} maps representative tests to the properties they exercise.

\begin{table}[t]
\centering
\caption{\textbf{Representative tests and the properties they exercise} (test names abbreviated from \texttt{tests/}).}
\label{tab:tests}
\small
\begin{tabularx}{\textwidth}{@{}Y l@{}}
\toprule
Test (module :: name) & Property \\
\midrule
environment :: invalid\_or\_stale\_basis & R1 stale rejection \\
environment :: pending\_survives\_restart\_and\_needs\_matching\_evidence & R2, R3 \\
environment :: adapter\_can\_reconcile\_uncommitted\_action\_before\_resuming & A2 reconciliation \\
environment :: accepted\_waits\_for\_outcome & R3 no silent success \\
environment :: new\_session\_releases\_only\_local\_ownership & R6 detach on session change \\
environment :: unrelated\_action\_and\_repeat\_receipt & R5 duplicate suppression \\
doorworld :: write\_failure\_leaves\_all\_steps\_uncommitted; commit\_and\_recover\_one\_receipt\_for\_four\_native\_inputs & A1/A2 multi-step atomicity \\
travel :: an\_interrupted\_step\_stays\_pending\_alone; a\_changed\_goal\_ends\_the\_travel\_for\_a\_new\_decision & routes (\cref{tab:travel}) \\
pacing :: applied\_control\_follows\_current\_effect\_after\_submission\_expires & mid-action control \\
learning\_review :: different\_action\_cannot\_claim\_a\_real\_receipt; submitted\_or\_unmatched\_actions\_do\_not\_verify\_effect & proposal validation \\
learning\_review :: completed\_action\_is\_measured\_at\_the\_same\_start & paired comparison \\
learning\_review :: measured\_case\_is\_only\_served\_after\_the\_learner\_requests\_it & recall audit \\
learning :: layout\_holdout\_and\_prediction\_controls; frozen\_knowledge\_matches\_native\_training\_receipts & LavaGap pipeline \\
training\_manifest :: foreign\_receipt\_cannot\_create\_or\_suppress\_a\_rule & rule provenance \\
cairnfall\_acceptance\_archive :: committed\_bytes\_match\_published\_digests & R0 commitments \\
scoring :: infrastructure\_outcomes\_are\_not\_paired\_wins\_or\_losses & evaluation semantics \\
\bottomrule
\end{tabularx}
\end{table}

\finding{\textbf{All checks that do not need the original game build or a model service pass.} Sixty-two episodes and 1,050 native steps replay exactly, the receipt-derived LavaGap rule reproduces its held-out score, the contract probes and 104 tests pass, and the CAIRNFALL commitments match. Apart from the paired LavaGap run, we did not re-execute any experiment live (R2).}

\section{Run-Time Behavior and Adapter Readiness}
\label{sec:runtime}

\subsection{Timing parameters}
The main cost of the contract is latency. \Cref{tab:timing} lists the timing parameters fixed by the runtime at the pinned commit. Sampling every 250 ms keeps the model's view fresh while it thinks. A completed action wakes the observer immediately. Adapter calls are bounded at 7 s, after which the worker is replaced without assuming non-execution. Model streams that stall for more than 12 s are aborted with backoff starting at 1 s. Continuous routes are bounded by 32 steps or 4 s.

\begin{table}[t]
\centering
\caption{\textbf{Timing parameters of the runtime} (from \texttt{DESIGN.md}, \nolinkurl{docs/adapters.md}, and \nolinkurl{runtime/environment.py}).}
\label{tab:timing}
\small
\begin{tabularx}{\textwidth}{@{}l l Y@{}}
\toprule
Parameter & Value & Purpose \\
\midrule
Observation sampling & every 250 ms, latest kept & fresh state while the model thinks \\
Snapshot freshness window & $[-0.5\,\text{s}, \tau]$ & reject clock-skewed or expired snapshots \\
Adapter call timeout & 7 s, then replace worker & bound stuck adapters (not proof of non-execution) \\
Worker restart overhead & $\approx$150 ms on next call & cost of discarding a suspect process \\
Model stall cutoff & 12 s without headers or stream data & abort stuck requests; backoff from 1 s \\
Travel bounds & 32 native steps, 4 s, 3 no-progress steps & bound unattended movement \\
Timed review & 1--600 s, scheduled by the model & re-check a waiting condition \\
Recent action history shown & up to 8 results with effects & short-term memory without full transcripts \\
\bottomrule
\end{tabularx}
\end{table}

\subsection{Reaction to mid-action events}
\begin{figure}[t]
\centering
\includegraphics[width=\textwidth]{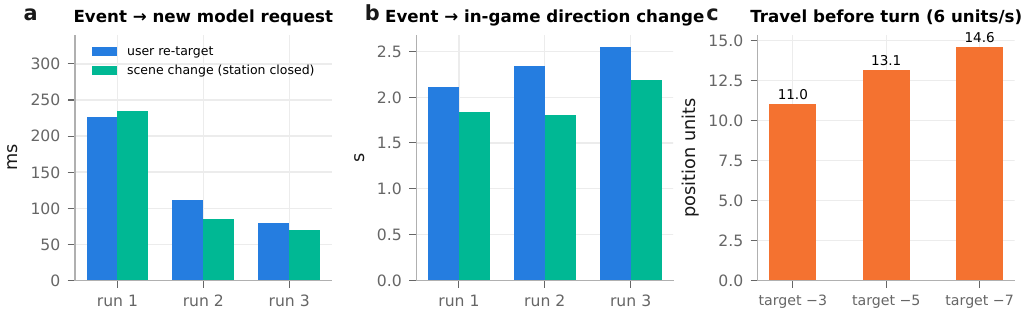}
\caption{\textbf{Reaction to mid-action events} (measurements reported in \nolinkurl{docs/runtime-latency.md}; three runs each, one-dimensional moving scenario at 6 units/s). \textbf{(a)} From the event (user redirect or station closure) to the new model request. \textbf{(b)} From the event to the in-game change of direction. \textbf{(c)} Distance travelled in the old direction before the turn, for the three redirect targets. New requests go out within tens to hundreds of milliseconds, while the physical turn takes about two seconds, most of it model deliberation during which the game keeps moving.}
\label{fig:latency}
\end{figure}

The repository reports latency measurements on an isolated one-dimensional moving scenario with the standard launcher and DeepSeek. We summarize them in \cref{fig:latency} without re-running them. In the first experiment, the user redirected a moving cart westward after the model had started deliberating at a fork, for three target positions. In all three runs the stale model request was cancelled before it submitted a tool call, and the new request stayed linked to the same movement action. The new request went out 79--226 ms after the instruction, and the in-game turn happened 2.11--2.55 s after it. Meanwhile the cart kept moving east by 11.0--14.6 position units at 6 units per second. All runs stopped at the western target and were confirmed by the original action's arrival receipt. A first version of the test adapter had exposed an obsolete fork hint and a same-direction control, which led every run to submit one redundant westward control. Reporting the adopted direction and its progress removed that duplicate (see failure mode F2 in \cref{sec:discussion}). In the second experiment, closing the cart's destination station mid-route triggered a new request 70--235 ms later. All three runs turned toward the other station within 1.81--2.19 s and completed inside the original action. In a stall test, a controlled scene stopped after its control's submission window had expired. The model request that included the stall went out 254 ms later, and movement resumed 1.40 s after that.

\paragraph{Interpretation} The measurements show where the latency comes from. Event detection and request issue take tens to hundreds of milliseconds, the model's deliberation takes about two seconds, and the game keeps executing the old intent throughout. This is intended, since pausing the world would change the task~\citep{realtimebench}. It is also the reason why CAIRNFALL delegates dodging to per-tick rules. The numbers come from three runs per condition in a toy scenario, and neither the repository nor this report makes claims about p95 latencies in real games.

\subsection{Commercial games: showcases and admission criteria}
\label{sec:showcases}
\begin{figure}[t]
\centering
\includegraphics[width=\textwidth]{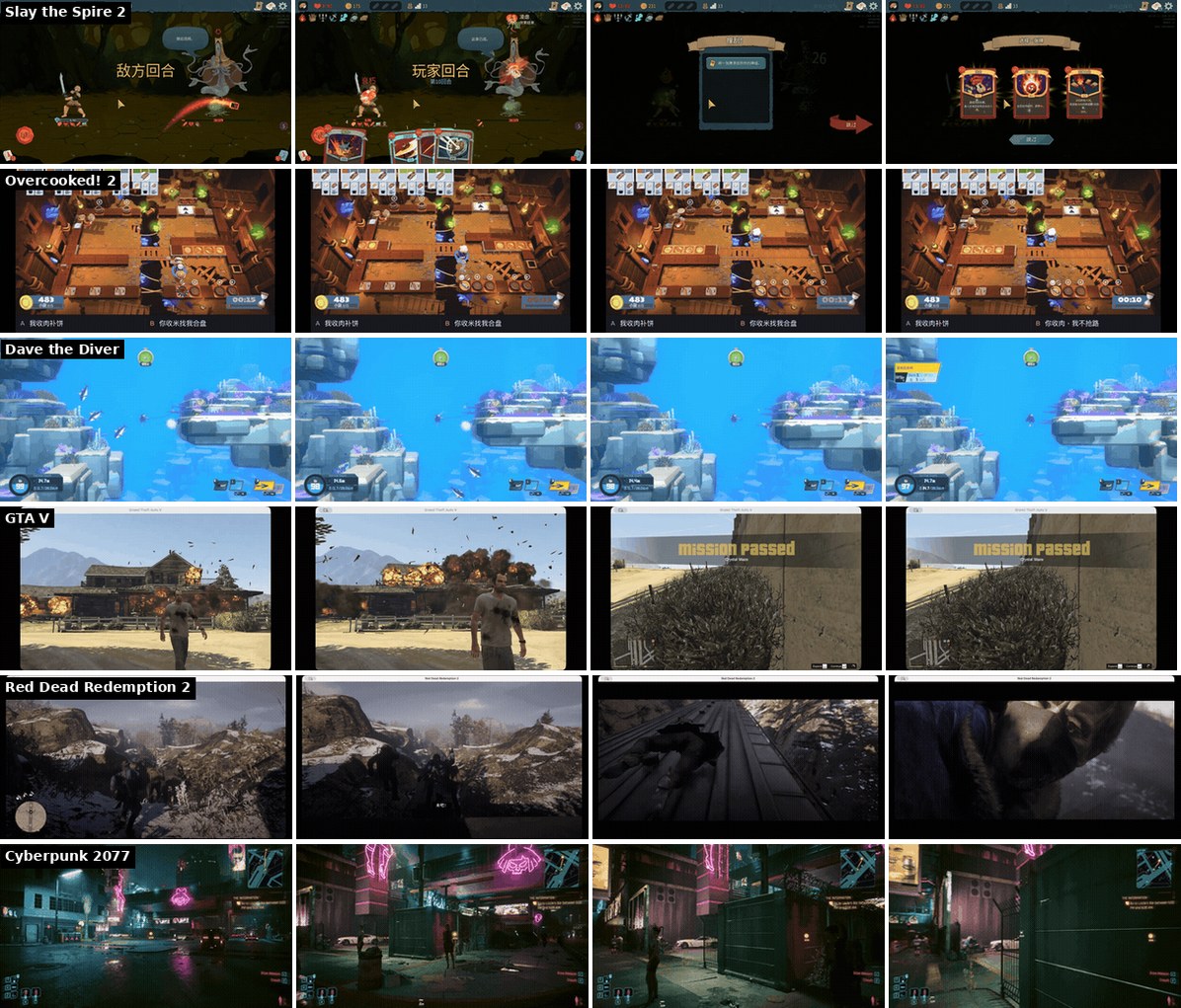}
\caption{\textbf{Commercial-game showcases} (frames from the repository's preview GIFs of successful recorded runs): Slay the Spire 2 (floor-33 boss defeated, card reward shown), Overcooked!\ 2 (two chefs, score 483), Dave the Diver (large fish caught), GTA V (``Crystal Maze'' mission passed), Red Dead Redemption 2 (jump from a ridge onto a moving train), Cyberpunk 2077 (walk to Lizzie's Bar after leaving the car). All six are showcases with candidate control layers and are not ranked tasks (\cref{tab:admission}). Footage belongs to the respective rights holders. Cover art and clips are reproduced at preview resolution for documentation.}
\label{fig:showcases}
\end{figure}

The repository presents six commercial games with recordings of successful runs and links to candidate open-source control layers (\cref{fig:showcases}): Slay the Spire 2 (autoSpire), Overcooked!\ 2 (CoChef), Dave the Diver (a co-op mod), GTA V (ScriptHookVDotNet), Red Dead Redemption 2 (Cradle's RDR2 environment~\citep{cradle}), and Cyberpunk 2077 (WkMCP's CETBridge). We treat them as \emph{showcases}, because their recordings do not establish that the run went through the RGE contract, that the start was resettable, or that the success was checked automatically. Slay the Spire 2 is the first planned commercial adapter. The project sets four admission criteria for a ranked task (\cref{tab:admission}): programmable resets, success events readable from game state, a pinnable environment version, and independent reproducibility. As of the pinned commit, no commercial title has been admitted. The framework's ranked evaluations are Super Mario Bros.\ (in the companion PlayBench report), the CAIRNFALL acceptance above, and the Taxi and MiniGrid archive.

\begin{figure}[t]
\centering
\includegraphics[width=\textwidth]{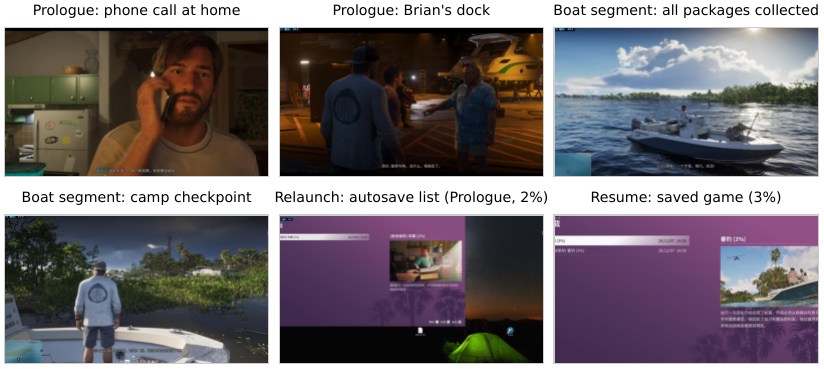}\\[4pt]
\includegraphics[width=\textwidth]{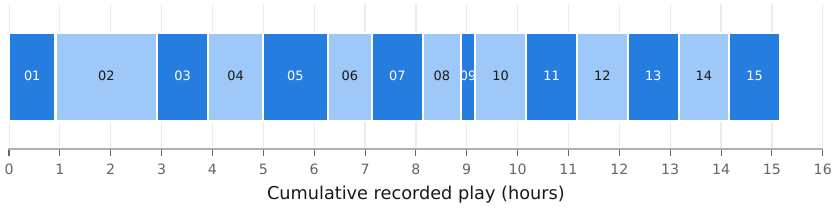}
\caption{\textbf{GTA VI run through an RSIGames-Play adapter} (2026-12-07/08; GPT-6.2 Sol, no human intervention). \emph{Top:} checkpoint screenshots captured during the run (capture overlay and desktop taskbar cropped). The last two show the load menu after a relaunch performed by the supervising program, with the autosave in the prologue (2\% story progress) and the resumed save (3\%). \emph{Bottom:} the 15 recorded segments on a cumulative time axis (909.5 min). Segment names are listed in \cref{tab:gta6}. GTA VI footage belongs to its rights holder and is reproduced at reduced resolution for research documentation.}
\label{fig:gta6}
\end{figure}

\paragraph{A long GTA VI run through the contract} After the pinned commit, on 2026-12-07 and 08, we ran GTA VI story mode through a new RSIGames-Play adapter that has not been released yet. Its \code{observe} combines screenshots with state read from the game. Its \code{act} sends commands into the game by script, and each command is closed by a receipt, as with every other adapter. GPT-6.2 Sol (\code{gpt-6.2-sol}) played the entire run, with no human intervention. The recording comprises 15 segments, 909.5 minutes (15.16 hours), and 45.71 GB of video (\cref{fig:gta6}; segment list in \cref{tab:gta6}). The segment titles trace the story from the prologue through a boat errand (all packages collected, a camp checkpoint), an escape from Hamlet, a sunrise RV drive, northern and western routes, impound attempts, a swamp escape, a disguise and save, and a truck sequence, to a final workshop segment. They also record recovery: one segment is a restart (\code{carl-restart}), and one consists of repeated impound attempts. One screenshot shows the game relaunched from the desktop and resumed from its autosave. This relaunch was performed by a supervising program. To our knowledge, this is the first commercial game run through the RGE contract, and it is by far the longest run of any adapter in this report. We have updated its status in \cref{tab:admission} from ``watching'' to ``recorded showcase''.

The run is still a showcase in the sense defined above, for three reasons. First, the adapter, decision logs, receipts, and recordings are not yet released, so readers cannot yet check the decisions, their timing, the receipts, or the absence of intervention, and \cref{tab:ladder} lists the run as a statement only. Second, the game offers no programmable reset or automatic success check, so the run cannot be repeated from the same state or scored. Third, a single run says nothing about how often such a run succeeds. Once the adapter and the logs are released, the receipt handling of \cref{sec:contract} can be checked on a commercial game. A reset and a success check would let GTA VI move toward an admitted task.

\begin{table}[t]
\centering
\caption{\textbf{Game references and their status} (transcribed from \nolinkurl{docs/games.md} at commit \texttt{100e0b9}). A title enters ranked evaluation only when it offers programmable resets, success events readable from game state, a pinnable environment version, and independent reproducibility. The reproducible stand-in column lists the open environments proposed for the same capability. $^\ast$Row updated after the pinned commit to reflect the run of 2026-12-07/08.}
\label{tab:admission}
\footnotesize
\setlength{\tabcolsep}{4pt}
\begin{tabularx}{\textwidth}{@{}>{\raggedright\arraybackslash}p{2.5cm} >{\raggedright\arraybackslash}p{3.1cm} >{\raggedright\arraybackslash}p{3.0cm} Y >{\raggedright\arraybackslash}p{2.3cm}@{}}
\toprule
Game & Capability probed & Control layer (license) & Reproducible stand-in & Status \\
\midrule
Super Mario Bros. & real-time progress, hazards, frozen-rule retest & framework runner & three start timings per stage & per-episode results published \\
Slay the Spire 2 & multi-step planning & autoSpire (MIT) & Slay the Spire + CommunicationMod & first planned adapter \\
Overcooked!\ 2 & state, adaptation, cooperation & CoChef (MIT) & Overcooked-AI with order changes or scripted partner & to be integrated \\
Dave the Diver & resource management & co-op mod (MIT) & to be selected & to be integrated \\
GTA V & real-time control & ScriptHookVDotNet (zlib) & open racing environment; SMB1 real-time track & to be integrated \\
Red Dead Redemption 2 & spatial navigation & Cradle RDR2 (MIT) & Minecraft (MineRL / Mineflayer) & to be integrated \\
Cyberpunk 2077 & spatial navigation & WkMCP CETBridge (MIT) & to be selected & to be integrated \\
GTA VI$^\ast$ & long-horizon story play & RSIGames-Play adapter: screenshots + game state, scripted input (not yet public) & to be selected & recorded showcase through the contract (15.16 h, 15 segments) \\
Custom fork-navigation & working memory & custom & fixed cues and forks, earlier hints masked & concept \\
\bottomrule
\end{tabularx}
\end{table}

\paragraph{Integration template} For a new game, the adapter developer first defines a resettable task judged by the game itself. \Cref{tab:newgame} gives the repository's worked example for Overcooked!\ 2. The same adapter then serves both training and retest, and the generic scorer aggregates outcomes, keeping infrastructure failures separate from gameplay outcomes. Before any learning study, the project recommends testing a new adapter with mismatched state, repeated IDs, lost receipts, restart recovery, and observation-only controls, which correspond to the failure windows in \cref{tab:failures}.

\begin{table}[t]
\centering
\caption{\textbf{Defining training and retest tasks for a new game} (worked example for Overcooked!\ 2 from \nolinkurl{docs/adapters.md}).}
\label{tab:newgame}
\small
\begin{tabularx}{\textwidth}{@{}l Y@{}}
\toprule
What to define & Kitchen example \\
\midrule
Goal and start & deliver given orders within the time limit; record kitchen layout, initial orders, and the two chefs' control split \\
Actions and evidence & record order and workstation state before each action, the chosen action, and the game-confirmed delivery or timeout \\
Training and retest & propose division-of-labor rules on a set of layouts; open held-out layouts only after freezing \\
Comparison metric & on-time delivery rate with and without hints, under the same partner policy, time, and action budget \\
\bottomrule
\end{tabularx}
\end{table}

\section{Discussion}
\label{sec:discussion}

\subsection{Benefits of the design}
With the RGE contract, three kinds of error that would otherwise go unnoticed become visible states. A stale decision produces a \texttt{rejected} receipt with a reason instead of acting on a world that has already changed. An ambiguous execution leaves an \texttt{unknown} intent that blocks further actions until evidence arrives, and the runtime never counts it as a success just because the tool call returned. An intent detached by a restart is recorded with \code{effect: unknown}. For learning, the same rules mean that the learner works only from what the game confirmed, and a proposed effect without confirmed execution or a reproducible start is returned as \emph{unknown}. In CAIRNFALL, the learner repeatedly declined to claim damage increases that its paired trials did not support, and it verified every adoption with a same-seed full game.

The contract is also small. Two required functions, seven statuses, and one write-ahead file are enough to connect a 37-line sandbox, Gymnasium environments, and a Godot game without changing the runtime. Most of the integration cost falls on the adapter. Adapters for games without a durable action history cannot recover across crashes, so their intents stay \texttt{unknown}. We consider this the correct behavior, because the runtime has no way of knowing what the game did~\citep{endtoend,flp}.

\subsection{Failure modes and open problems}
We list the failure modes that we consider most important.
\begin{enumerate}[label=\textbf{F\arabic*},leftmargin=2.2em]
  \item \textbf{Lost evidence blocks progress.} If an adapter loses a receipt and cannot reconcile, the environment waits. This is safe but can stall long unattended runs. A bounded \emph{abandon} path that records a loss without claiming completion would be a useful extension.
  \item \textbf{Adapter-induced duplicates.} The latency study (\cref{sec:runtime}) showed that an adapter exposing obsolete candidates led every run to submit a redundant control. The runtime cannot detect semantically redundant actions. Adapter quality therefore affects the measured results.
  \item \textbf{Liveness under strict revisions.} Every revision change invalidates in-flight decisions. Scenes that change faster than the model decides can starve it. Situation keys, continuous routes, and per-tick rules are the current mitigations, but there is no liveness guarantee.
  \item \textbf{Hidden state in paired comparisons.} Equal public state and an equal state hash do not imply equal hidden engine or random-number state. CAIRNFALL's replay trials reproduce player damage exactly, but boss HP drifts by one to four hits, which the learner had to treat as noise. Full-state forking and calibration of single-pair verdicts remain open.
  \item \textbf{Information access shapes results.} Reading game source and training on the target encounter are legitimate experimental conditions. They must be disclosed, and results obtained under them should not be assumed to hold without them.
  \item \textbf{Rule libraries grow per boss.} Ten of the seventeen frozen rules are boss-specific, and eight never fire in acceptance. Without pruning or generalization pressure, a rule library can grow linearly with content. Rule minimization and transfer across bosses are open problems.
  \item \textbf{Redundant knowledge shows no gain.} A frozen rule can only help where it tells the agent something new. On LavaGap the adapter's own effect preview already states what the rule predicts, so the paired test sits at ceiling (\cref{sec:lavagap}). Paired evaluations must be designed so that the rule's information is not available by another route.
  \item \textbf{Harness details change behavior.} Removing an optional schema field shifted a model from acting to observing at a fatal checkpoint (\cref{fig:probes}). Comparisons must hold the tool schema fixed and report it.
  \item \textbf{Showcases do not replace benchmarks.} Recordings of successful commercial-game runs show that control is feasible, but they do not show contract conformance, resettability, or rankable success. The 15-hour GTA VI run through the contract shows that long sessions are possible, but without a reset, a success check, and public decision logs, its length cannot serve as a score.
  \item \textbf{The adapter must be trusted.} A buggy or malicious adapter can fabricate receipts. Signing receipts on the game side, or cross-checking them against recordings, would reduce how much the adapter has to be trusted.
\end{enumerate}

\subsection{Threats to validity of this report}
\textbf{Construct.} Our probes use the sandbox adapter, which is simple by design. They show how the runtime behaves, but they do not show that other adapters conform. \textbf{Internal.} The CAIRNFALL run had a single candidate, a single training run, generous information access, and one party acting as operator and auditor. \textbf{External.} Our offline evidence covers Taxi and MiniGrid, plus a ledger-level check of one Godot game. Commercial games have not been run through the contract in a ranked setting. The GTA VI run used the contract but is unranked and its logs are not yet public. \textbf{Reliability.} We executed the offline replay, LavaGap pipeline, probes, and tests on Linux with Python 3.13 and Node 22, whereas the project's CI uses Python 3.12 and Node 24. Latency figures are repository measurements that we did not re-run.

\subsection{Ethics and broader impact}
The framework controls games on the user's own machine through local adapters. Keys stay in environment variables or the system keychain and are passed only to child processes. Research logs keep invocation configuration but drop secrets and personal data. Code is Apache-2.0. Game media belong to their rights holders, recordings are linked rather than redistributed where licenses require, and no ROM is distributed. A container image would not by itself grant redistribution rights. The project names recursive self-improvement as a goal. In its current state, the project has a fixed learning procedure that writes and freezes rules under evidential constraints and validates them on sealed seeds, and the recursive step is not yet implemented. Self-improving systems raise known concerns about specification gaming and unvalidated changes~\citep{concreteproblems,skalse2022,lehman2020}. The project uses freezing, hashing, held-out acceptance, and rollback as safeguards, and any future recursive extension should keep them.

\section{Conclusion}
\label{sec:conclusion}
RSIGames-Play is built on a simple observation. If an agent cannot tell whether its action happened, it cannot learn what the action did. The framework addresses this with a receipt-grounded execution contract. Snapshots carry session, revision, and expiry. Intents are re-checked at the execution boundary and written ahead, outcomes are accepted only on matching terminal receipts, and ambiguous outcomes stay visible as \texttt{unknown}. On top of the contract, a learning interface accepts claims only when they are backed by receipts and pre-declared paired comparisons, and it returns \emph{unknown} by default. We described what the design enforces, what it leaves to the adapter, and what it does not guarantee, and then examined three bodies of evidence. A learner starting from empty knowledge wrote a controller that won 28 of 30 sealed-seed games of a real-time boss fight, and all of its commitments match. An archive of 62 episodes replays exactly. A receipt-derived rule reproduces its held-out precision, and its first paired test in play runs end to end but stays at ceiling, because the adapter already gives the agent the same information. In addition, GPT-6.2 Sol played GTA VI for 15 hours through the same contract, without human intervention and with automatic relaunch. This shows that the contract can support long commercial-game sessions, although the run is not a benchmark. Our next steps follow from the failure modes above. They include paired tests in which the rule carries information the agent lacks, full-state forking and calibration for paired evidence, adapters for commercial games that meet the admission criteria, independent replication at the live level, and finally the recursive step, in which the learning procedure changes how it proposes and selects rules and has to justify each change on fresh tasks.

\section*{Acknowledgments}
\addcontentsline{toc}{section}{Acknowledgments}
{\sloppy We thank the repository's acknowledged contributors, the maintainers of Gymnasium, MiniGrid, and Godot, the author of the pi coding-agent runtime~\citep{pi}, and the authors of the open control layers referenced in \cref{tab:admission}.\par}

\phantomsection
\addcontentsline{toc}{section}{References}
\bibliography{refs}

\clearpage
\appendix
\renewcommand{\thefigure}{S\arabic{figure}}
\renewcommand{\thetable}{S\arabic{table}}
\setcounter{figure}{0}
\setcounter{table}{0}
\appendixcontents
\section{Adapter Reference}
\label{app:adapter}

\paragraph{Required functions} \code{observe(root) -> dict} and \code{act(root, intent) -> dict}, both synchronous. The adapter module stays resident in the observer and tool-worker processes and handles many calls. Each call must read the scene from \code{root} or the game itself, never from module variables, although immutable data such as action tables and map legends may be cached. Editing the adapter file causes the runtime to load it into a fresh process before the next call, and an error or a 7-second timeout also replaces the process.

\paragraph{Optional hooks} \code{reconcile\_pending(root, intent)}: called under the environment lock, after a restart in the same session, when no matching receipt is visible. It must only confirm results that already happened. It returns \code{None} when the evidence is insufficient. Otherwise it saves and returns a terminal receipt matching the intent's ID and session, and \code{observe} continues to report that receipt until a newer one exists. \code{cancel(root, parent, request)} and \code{review(root, request)}: in-flight control of a running intent declared in \code{ongoing.id}. Both must return quickly, deduplicate by ID, and check control authority at the moment of effect. \code{EXPERIENCE\_FILES} and \code{features(observation)}: register reviewed experience files by \code{(game, version)} and extract player-visible features for rule matching (\cref{sec:hints}).

\paragraph{Validation performed by the runtime on every snapshot} Non-empty string \code{session}, \code{revision}, and \code{goal}; \code{actions} a list of objects with unique non-empty string IDs; mid-action \code{relation} in \{\code{parallel}, \code{replace}\}; \code{situation.key} a non-empty string if present; finite \code{observed\_at} and positive finite \code{valid\_for}; age within $[-0.5\,\text{s}, \tau]$, else \code{stale\_observation}. Receipts from \code{act} must echo the intent's ID and session and carry a status in $\mathcal{S}$, else the runtime returns \texttt{unknown}.

\paragraph{The complete sandbox adapter} The repository's minimal adapter, reproduced verbatim (Apache-2.0), shows the whole contract in 37 lines. It reads the world from \code{root}, rejects on any mismatch of session, revision, or action, increments the revision on every effect, and stores the receipt as \code{last\_result}.
\begin{snippetbox}[\nolinkurl{adapters/sandbox.py} (commit \texttt{100e0b9})]
\begin{lstlisting}[language=Python]
"""Tiny local world. Only this adapter knows what advancing a marker means."""
import json
import time

from environment import write_json


def world(root):
    return json.loads((root / "fixture.json").read_text(encoding="utf-8"))


def observe(root):
    state = world(root)
    position = state["position"]
    target = state["destination"]
    reason = "paused" if state.get("paused") else "goal_completed" if position == target else None
    return {"ready": reason is None, "reason": reason,
            "session": state["session"], "revision": str(state["revision"]),
            "goal": f"Move the marker to position {target}.",
            "observed_at": time.time(), "valid_for": 30, "facts": {"position": position, "destination": target},
            "actions": [] if position == target else [{"id": "advance", "description": "Move one step toward the destination"}],
            "last_result": state.get("last_result")}


def act(root, intent):
    state = world(root)
    receipt = {"id": intent["id"], "session": intent["session"]}
    if (state.get("paused") or state["session"] != intent["session"] or
            str(state["revision"]) != intent["revision"] or intent["action"] != "advance" or
            state["position"] == state["destination"]):
        return {**receipt, "status": "rejected", "reason": "world_changed"}
    state["position"] += 1 if state["position"] < state["destination"] else -1
    state["revision"] += 1
    receipt.update(status="completed", position=state["position"])
    state["last_result"] = receipt
    write_json(root / "fixture.json", state)
    return receipt
\end{lstlisting}
\end{snippetbox}

\section{Contract Probe Outputs}
\label{app:probes}
Verbatim JSON returned by \textsc{Exchange} in probes P1--P10 (\cref{tab:probes}), executed for this report on Linux with Python 3.13 against \nolinkurl{runtime/environment.py} at commit \texttt{100e0b9}. Timestamps are Unix seconds at execution time.
\begin{snippetbox}[\texttt{contract\_probes.json}]
\begin{lstlisting}[language=json,basicstyle=\ttfamily\tiny]
{
 "P1_snapshot": {
  "ready": true,
  "reason": null,
  "session": "s-001",
  "revision": "0",
  "goal": "Move the marker to position 3.",
  "observed_at": 1796831595.345,
  "valid_for": 30,
  "facts": {
   "position": 0,
   "destination": 3
  },
  "actions": [
   {
    "id": "advance",
    "description": "Move one step toward the destination"
   }
  ],
  "last_result": null
 },
 "P2_completed": {
  "id": "i-41",
  "session": "s-001",
  "status": "completed",
  "position": 1
 },
 "P2_pending_file_after": false,
 "P3_duplicate": {
  "id": "i-41",
  "session": "s-001",
  "status": "completed",
  "position": 1
 },
 "P3_position_unchanged": true,
 "P4_stale_revision": {
  "status": "rejected",
  "reason": "observation_changed"
 },
 "P5_expired": {
  "status": "rejected",
  "reason": "observation_changed"
 },
 "P6_off_menu": {
  "status": "rejected",
  "reason": "observation_changed"
 },
 "P7_crash_receipt": {
  "status": "unknown",
  "id": "i-45",
  "reason": "simulated crash after dispatch"
 },
 "P7_pending_persisted": {
  "id": "i-45",
  "session": "s-001",
  "revision": "1",
  "action": "advance",
  "expires_at": 1796831600.3471437
 },
 "P7_next_observation_pending": "i-45",
 "P7_next_observation_actions": [
  "agent:continue"
 ],
 "P7_ongoing": {
  "id": "i-45",
  "decision_revision": "1",
  "action": "advance",
  "trigger": "awaiting_receipt"
 },
 "P8_new_intent_while_pending": {
  "status": "rejected",
  "reason": "unresolved_action",
  "pending": {
   "id": "i-45",
   "session": "s-001",
   "revision": "1",
   "action": "advance",
   "expires_at": 1796831600.3471437
  }
 },
 "P9_pending_after_session_change": false,
 "P9_detached_record": {
  "intent": {
   "id": "i-45",
   "session": "s-001",
   "revision": "1",
   "action": "advance",
   "expires_at": 1796831600.3471437
  },
  "reason": "session_changed",
  "effect": "unknown"
 },
 "P9_new_session_actions": [
  "advance"
 ],
 "P10_mismatched_receipt": {
  "status": "unknown",
  "id": "i-47",
  "reason": "invalid adapter receipt"
 }
}
\end{lstlisting}
\end{snippetbox}

\section{Learning-Layer Prompts}
\label{app:prompts}
The review loop sends the learner a fixed instruction and a JSON packet with the episode's observations, linked receipts, unconfirmed submissions, and forkable observation events. When recall is enabled, a catalog of the learner's own measured cases is also sent, and the recall instruction is prepended. Both instructions are reproduced verbatim from \nolinkurl{learning/review.py}.
\begin{snippetbox}[\texttt{INSTRUCTIONS}]
\begin{lstlisting}[basicstyle=\ttfamily\scriptsize]
You are the learning layer reviewing a new GameAgent episode. Use the observations and
linked receipts as evidence. Infer what to check and decide how to check it yourself.
Return a JSON object with finding {action, completed_receipts} and decision.
In completed_receipts, cite the native string IDs found at commands[].receipt.id.
Use an empty array if no receipt confirms the action was completed.
If a controlled check can resolve an uncertainty, set decision to "compare" and add
experiment {question, observation_event, control_action, candidate_action, fact, prediction}.
Choose a forkable observation, an action ID from its menu in each arm (or null for an observation-only
control), a top-level observed fact, and its distinct expected values in prediction {control, candidate}.
Use exact IDs. A completed receipt establishes execution, not what would have happened in the control.
If no justified comparison can be run, set decision to "keep" and give a reason.
\end{lstlisting}
\end{snippetbox}
\begin{snippetbox}[\texttt{RECALL\_INSTRUCTIONS}]
\begin{lstlisting}[basicstyle=\ttfamily\scriptsize]
A catalog of your own previously measured checks is available. If useful, first return
a JSON object with a single lookup field containing the case ID. You will get its measured evidence
and can then propose a check for this episode. Otherwise submit the proposal directly.
\end{lstlisting}
\end{snippetbox}
\noindent A proposal is retried at most once, with the validator's error message appended, before the review fails. The returned feedback contains the number of proposal attempts, the proposal time, the finding, and, for comparisons, the verdict with measured and predicted values and the comparison time.

\section{CAIRNFALL: Conditions and Complete Ledgers}
\label{app:cf}

\begin{table}[h]
\centering
\caption{\textbf{Frozen experimental conditions} of acceptance protocol v2.1 (translated from \texttt{protocol.md}). Any change starts a new run; earlier results may not be carried over.}
\label{tab:cf-conditions}
\small
\begin{tabularx}{\textwidth}{@{}l Y@{}}
\toprule
Item & Value \\
\midrule
Game & original \texttt{CAIRNFALL-game-only}, build SHA-256 \texttt{cf211763\ldots ef8e} \\
Acceptance level & boss 10, Zheryx; Warden; Wayfarer; solo; 0.75 speed; 9,310 HP \\
GameAgent model & DeepSeek Flash (official) \\
Learner model & OpenAI \code{gpt-6.2-astra}, reasoning effort high; not to be changed \\
Control code & v2 trainer, host rule engine, binding-revision flow; code hashes recorded at launch \\
What the learner may change & per-tick control rules, GameAgent hints and guidance, native binding (revisions must recompile, pass a probe run and the contract check) \\
Training budget & $\le$ 90 games, $\le$ 260 paired replay trials, $\le$ 8 binding revisions, $\le$ 16 games per level \\
Tick limit per game & as in the joint version's formal blind test (11,100 in the freeze record) \\
Training levels & bosses 1--9 plus boss 10 (Zheryx), added at a whole-game boundary and logged \\
Zheryx training seeds & non-sealed seeds only, avoiding 125601--125630 \\
Isolation & sandbox profile SHA-256 \texttt{394b6564\ldots}: learner reads only its run workspace and the original game \\
Roles & learner; operator \emph{and} auditor (one party); user approves changes and decides \\
\bottomrule
\end{tabularx}
\end{table}

\begin{table}[h]
\centering
\caption{\textbf{Training ledger} (18 games, chronological). ``Boss HP'' is the percentage of boss health left at the end; ``Player HP'' at the end (0 on a wipe).}
\label{tab:cf-train}
\small
\begin{tabular}{@{}l l c l r r r r@{}}
\toprule
Game & Boss & Controller & Result & Final tick & Boss HP (\%) & Player HP & Hits \\
\midrule
\tabinput{tables/cf-training.tex}
\bottomrule
\end{tabular}
\end{table}

\begin{table}[h]
\centering
\caption{\textbf{Controller versions.} Rule, hint, and guidance counts per version, and creation time (UTC, 2026-12-03).}
\label{tab:cf-versions}
\small
\begin{tabular}{@{}l c c c c@{}}
\toprule
Version & Rules & Hints & Guidance lines & Created \\
\midrule
\tabinput{tables/cf-controllers.tex}
\bottomrule
\end{tabular}
\end{table}

\begin{table}[h]
\centering
\caption{\textbf{All 21 paired replay trials.} Window in ticks; deltas are candidate minus control at the window end (negative boss-HP delta = more damage dealt by the candidate). ``Wipe'' = the candidate branch died inside the window. ``Adopted'' = version the candidate became.}
\label{tab:cf-trials}
\small
\resizebox{\textwidth}{!}{%
\begin{tabular}{@{}l l c c c c c l c@{}}
\toprule
Trial & Source game & Window & Length & $\Delta$hits & $\Delta$player HP & $\Delta$boss HP & Candidate & Adopted \\
\midrule
\tabinput{tables/cf-trials.tex}
\bottomrule
\end{tabular}}
\end{table}

{\small
\begin{longtable}{@{}c c l r c r r c r@{}}
\caption{\textbf{All 30 sealed-seed acceptance games} of frozen controller v8 against Zheryx, in ledger order. Every game record carries freeze SHA-256 \texttt{d99e215a\ldots2ab57}; all games completed on the first attempt.}\label{tab:cf-games}\\
\toprule
\# & Seed & Outcome & Final tick & Hits & Player HP & Boss HP (\%) & Commands & Rule firings \\
\midrule
\endfirsthead
\toprule
\# & Seed & Outcome & Final tick & Hits & Player HP & Boss HP (\%) & Commands & Rule firings \\
\midrule
\endhead
\bottomrule
\endfoot
\tabinput{tables/cf-acceptance.tex}
\end{longtable}
}

\section{Learner Reasoning: Controller Rationales}
\label{app:rationales}
The ledger stores a rationale for every controller version, written by the learner after its paired trials. We translate them in full from the original Chinese, keeping every number, ID, and hedge. The excerpts are the learner's own account. Their numbers agree with the trial and game ledgers above, but the reasons they give are the learner's interpretation and have not been verified as causal facts.
\begin{description}[leftmargin=1.2em,style=nextline,itemsep=3pt]
\item[v0] Empty start.
\item[v1 (after e001-morok)] Confirmed: e001-morok died at tick 7360. In t001 the same-window control branch also died; in the candidate branch the side-roll fired 3 times, took 2 fewer hits, and survived with 14.296 HP, without a kill. The candidate's remaining boss HP was 8.5 \emph{higher} than the control's, so increased damage cannot be claimed. Hypothesis: continuous reservation increases output; the offense rules did not fire in this window and must be verified in the next game.
\item[v2 (after e004-ghaer)] Confirmed: e004-ghaer recorded a perfect dodge and death at the same tick 7718, when the red circle and the yellow fan resolved simultaneously. In t002 the control branch died at tick 7453; in the candidate branch the leave-circle rule fired for 331 ticks, took 1 fewer hit, and lived to tick 7718 with 6.637 HP, without a kill. Adopt this movement change. The two branches survived for different durations, so the boss-HP difference of 638.852 cannot be read as increased damage. Hypothesis: leaving the circle early across the whole game preserves more offensive opportunities; must be verified by a replay of the game.
\item[v3 (after e006-korvath)] Adopt t006's roll-on-lock. e006-korvath side-rolled at tick 4931 and was still knocked down by \texttt{wake\_dash} at tick 4935. In t006 the same-window control died at tick 4935; the candidate took 4 fewer hits and kept 53.346 HP, without a kill. The candidate's boss HP was 24.67 higher than the control's, which does not establish increased damage. t005's reverse-walk candidate already died at tick 4570; not adopted. Hypothesis: rolling earlier preserves later damage opportunities; must be verified on a full game with the same seed.
\item[v4 (after e011-umbra)] Adopt the t009 candidate, prioritizing damage avoidance. e011-umbra side-rolled 4 ticks before both \texttt{gullet} and \texttt{devour} hits, yet was still hurt at tick 5825 and died at 6608, with 24.24\% boss HP left. In t009, the candidate that leaves the area after \texttt{gullet} locks took 3 fewer hits than the control and kept 37.437 more HP; boss HP was 153.480 \emph{higher}, so increased damage is not confirmed. Evidence for \texttt{devour} is weaker: t007's candidate died before the window and the rule never fired; in t008 the control died and the candidate kept 3.522 HP but took 1 more hit. Hypothesis: leaving early preserves later damage time; a kill must be verified on a full game with the same seed.
\item[v5 (after e012-umbra)] Adopt t010's radial exit rule. e012-umbra side-rolled at tick 6199 and still died at tick 6203 when \texttt{the\_maw} resolved, with 37.01\% boss HP left. In t010 the same-window control died; the candidate started leaving 95 ticks earlier, took 1 fewer hit, and kept 33.171 HP. The 82.75 lower boss HP is within replay noise; only damage avoidance in this window is confirmed, a full-game kill is not yet verified.
\item[v6 (after e013-umbra)] e013-umbra died when \texttt{devour} resolved, with 967.59 boss HP left. t015's counter rule fired once; at window end the boss had 347.825 less HP than in the control, and both branches took 5 hits and kept 111.088 HP. Adopt this rule; do not adopt t014's center-side route, whose candidate took 3 more hits than the control. A full-game kill is not yet verified.
\item[v7 (after e015-kaelum)] Only add the \texttt{crownfall} radial exit. e015-kaelum side-rolled at tick 4864, was still hit at 4868, and eventually died. In t019 the new rule fired for 108 ticks; at window end the candidate took 3 fewer hits and kept 61.009 more HP, with 104.24 more boss HP left; t018's sideways exit took only 1 fewer hit with 1068.65 more boss HP left. Choose the radial route; a full-game kill remains to be verified.
\item[v8 (after e017-zheryx)] Adopt t021's two movement rules. e017-zheryx was still hit after side-rolls at ticks 3423 and 3450, and died at tick 4243. In t021 the two new rules each fired for 144 ticks; at window end the candidate had taken 6 hits in total against the control's 13 and kept 98.257 more HP. Boss HP was only 7.2 lower, which is insufficient to confirm increased damage. t020's candidate died before the window, so the sidestep effect was not measured. Whether the full game can be won remains to be verified.
\item[Freeze decision (v8)] Against Zheryx with the same seed, v7 took 15 hits and died with 28.7\% boss HP left; v8 took only 6 hits, and the player completed the kill with native damage of 6398 (basic attacks) and 2119 (skills). In t021, leaving after lock and circling behind during warnings took 7 fewer hits than the control, which supports damage avoidance but does not confirm increased damage. Evidence: e017-zheryx, e018-zheryx.
\end{description}

\section{Frozen Controller v8}
\label{app:controller}
The complete controller frozen in \texttt{freeze.json}, condensed to one header line, one condition, and one action per rule. The two Chinese strings (hint note and guidance) are replaced by bracketed translations, and everything else is verbatim. Field names refer to the learner-written binding's snapshot: \code{it\_*} iterates over hazards (\code{for\_each}); \code{reserve\_left} is the remaining offense reservation.
\begin{snippetbox}[\texttt{freeze.json}: \texttt{controller} (17 rules)]
\begin{lstlisting}[basicstyle=\ttfamily\tiny,breaklines=true]
{"id": "leave_bolt", "priority": 100, "hold": 1, "cooldown": 0, "for_each": "hazards"}
  when: boss_id == "zheryx" and it_id == "quick_bolt" and not it_tracking and tick >= it_lock_tick and it_eta_ticks >= 0
  do:   {"toward": ["boss_position_x - 4 * cos(atan2(it_origin_z - boss_position_z, it_origin_x - boss_position_x))", "boss_position_z - 4 * sin(atan2(it_origin_z - boss_position_z, it_origin_x - boss_position_x))"]}
{"id": "behind_fan_line", "priority": 98, "hold": 1, "cooldown": 0, "for_each": "hazards"}
  when: (it_id == "stormfan" or it_id == "ripline" or it_id == "quick_dash") and boss_id == "zheryx" and not it_tracking and it_eta_ticks >= 0 and it_eta_ticks <= 90
  do:   {"toward": ["it_origin_x - 2.8 * it_facing_x", "it_origin_z - 2.8 * it_facing_z"]}
{"id": "crownfall_radial", "priority": 100, "hold": 1, "cooldown": 0, "for_each": "hazards"}
  when: boss_id == "kaelum" and it_id == "crownfall" and not it_tracking and it_eta_ticks >= 0 and it_eta_ticks <= 12 + 60 * max(0, it_radius + 1.2 - boss_distance) / max(0.1, player_speed)
  do:   {"toward": ["it_origin_x + (it_radius + 1.2) * cos(atan2(player_position_z - it_origin_z, player_position_x - it_origin_x))", "it_origin_z + (it_radius + 1.2) * sin(atan2(player_position_z - it_origin_z, player_position_x - it_origin_x))"]}
{"id": "counter_devour", "priority": 80, "hold": 1, "cooldown": 10, "for_each": "hazards"}
  when: boss_id == "umbra" and it_id == "devour" and boss_counter_open and player_counter_lock_ticks == 0 and boss_distance <= player_basic_reach
  do:   {"counter": true}
{"id": "clear_maw", "priority": 100, "hold": 1, "cooldown": 0, "for_each": "hazards"}
  when: boss_id == "umbra" and it_id == "the_maw" and not it_tracking and not it_pool and it_eta_ticks >= 0 and it_eta_ticks <= 95
  do:   {"toward": ["it_origin_x + (it_radius + 1.2) * cos(atan2(player_position_z - it_origin_z, player_position_x - it_origin_x))", "it_origin_z + (it_radius + 1.2) * sin(atan2(player_position_z - it_origin_z, player_position_x - it_origin_x))"]}
{"id": "clear_gullet", "priority": 100, "hold": 1, "cooldown": 0, "for_each": "hazards"}
  when: boss_id == "umbra" and it_id == "gullet" and not it_pool and not it_tracking and tick >= it_lock_tick and it_eta_ticks >= 0
  do:   {"toward": ["it_origin_x - it_facing_x * (it_radius + 1.0)", "it_origin_z - it_facing_z * (it_radius + 1.0)"]}
{"id": "clear_devour", "priority": 100, "hold": 1, "cooldown": 0, "for_each": "hazards"}
  when: boss_id == "umbra" and it_id == "devour" and not it_tracking and it_eta_ticks >= 0 and it_eta_ticks <= 90
  do:   {"toward": ["it_origin_x + it_facing_x * (it_radius + 1.2)", "it_origin_z + it_facing_z * (it_radius + 1.2)"]}
{"id": "roll_locked_line", "priority": 100, "hold": 10, "cooldown": 20, "for_each": "hazards"}
  when: boss_id == "korvath" and it_red and it_shape == 3 and it_inside and tick >= it_lock_tick and it_eta_ticks >= 0 and player_iframe_ticks_left == 0 and player_stamina >= player_dodge_cost and since_dodge > 12
  do:   {"direction": ["it_facing_z", "0 - it_facing_x"], "dodge": true}
{"id": "sidestep", "priority": 99, "hold": 1, "cooldown": 12, "for_each": "hazards"}
  when: it_inside and not it_pool and it_eta_ticks >= 0 and it_eta_ticks <= 5 and player_iframe_ticks_left == 0 and player_stamina >= player_dodge_cost and since_dodge > 12
  do:   {"direction": ["boss_facing_z", "0 - boss_facing_x"], "dodge": true}
{"id": "clear_slam", "priority": 90, "hold": 1, "cooldown": 0, "for_each": "hazards"}
  when: boss_id == "ghaer" and it_red and it_shape == 0 and not it_tracking and not it_pool and it_eta_ticks >= 0
  do:   {"toward": ["it_origin_x - it_facing_x * (it_radius + 0.8)", "it_origin_z - it_facing_z * (it_radius + 0.8)"]}
{"id": "close", "priority": 10, "hold": 1, "cooldown": 0}
  when: boss_distance > player_basic_reach - 0.4
  do:   {"toward": ["boss_position_x", "boss_position_z"]}
{"id": "aim", "priority": 5, "hold": 1, "cooldown": 0}
  when: boss_hp > 0
  do:   {"aim": ["boss_position_x", "boss_position_z"]}
{"id": "finish", "priority": 50, "hold": 1, "cooldown": 1}
  when: reserve_left > 0 and kit_slot_3_ready and boss_distance <= kit_slot_3_hit_reach
  do:   {"skill": 3}
{"id": "bash", "priority": 40, "hold": 1, "cooldown": 1}
  when: reserve_left > 0 and kit_slot_0_ready and boss_distance <= kit_slot_0_hit_reach
  do:   {"skill": 0}
{"id": "charge_ghaer", "priority": 30, "hold": 1, "cooldown": 1}
  when: boss_id == "ghaer" and hazards_count == 0 and reserve_left > 0 and kit_slot_2_ready and boss_distance <= kit_slot_2_hit_reach
  do:   {"skill": 2}
{"id": "charge_other", "priority": 30, "hold": 1, "cooldown": 1}
  when: boss_id != "ghaer" and reserve_left > 0 and kit_slot_2_ready and boss_distance <= kit_slot_2_hit_reach
  do:   {"skill": 2}
{"id": "basic", "priority": 20, "hold": 1, "cooldown": 0}
  when: reserve_left > 0 and player_attack_cd_ticks_left == 0 and boss_distance <= player_basic_reach
  do:   {"attack": true}
hints: [{"id": "renew", "when": "reserve_left <= 0", "recommend": "reserve_90", "note": "<renew to keep offense going>"}]
guidance: ["<keep renewing reserve_90; leave movement to the rules>"]  (original in Chinese)
telemetry: {"sample_ticks": 15, "collect": ["player_hurt", "rally_started", "punish_window_opened", "perfect_dodge", "encounter_ended"]}
\end{lstlisting}
\end{snippetbox}

\section{Archived Replay Set}
\label{app:archive}
{\footnotesize
\setlength{\tabcolsep}{3pt}
\begin{longtable}{@{}l l r r r l r@{}}
\caption{\textbf{The 62 archived episodes} replayed by \nolinkurl{benchmarks/replay.py}. ``Optimal'' is the recorded reference number of native steps where available; ``Requests'' counts model requests.}\label{tab:archive}\\
\toprule
Episode & Environment & Seed & Steps & Optimal & Outcome & Requests \\
\midrule
\endfirsthead
\toprule
Episode & Environment & Seed & Steps & Optimal & Outcome & Requests \\
\midrule
\endhead
\bottomrule
\endfoot
\tabinput{tables/archive.tex}
\end{longtable}
}

\section{LavaGap Rule Learning: Verbatim Output}
\label{app:lavagap}
Output of \texttt{python -m learning.lavagap --show-revision} at commit \texttt{100e0b9} (model-free; executed for this report). It shows the action-only hypothesis with its 154 counterexamples, the frozen rule after conditioning on the visible front tile with its two source receipts, and the held-out confusion counts.
\begin{snippetbox}[\texttt{learning.lavagap --show-revision}]
\begin{lstlisting}[basicstyle=\ttfamily\tiny]
lavagap-v1: 12 training episodes (seed 24); 64 held-out seeds 1000..1063
Action-only hypotheses and counterexamples from training:
[
  {
    "action": "forward",
    "counterexamples": 154,
    "first_counterexample": {
      "episode": "holdout/lava24",
      "step": 1,
      "front_tile": "."
    }
  }
]
Frozen rules after conditioning on the front tile:
[
  {
    "front_tile": "~",
    "action": "forward",
    "observed_outcome": "immediate_loss",
    "evidence": [
      {
        "episode": "holdout/lava24",
        "step": 2
      },
      {
        "episode": "effects/lava24",
        "step": 6
      }
    ],
    "counterexamples": 0
  }
]
Excluded 11 seeds matching the training layout; scored 53 seeds across 14 distinct unseen layouts.
predictor                 TP    FP    TN    FN
frozen_experience         47     0  1759     0
adapter_effect            47     0  1759     0
action_only               47   546  1213     0
\end{lstlisting}
\end{snippetbox}

\section{Runs After the Pinned Commit}
\label{app:paired}
Two bodies of evidence in this report were produced after commit \texttt{100e0b9}: the paired LavaGap evaluation (\cref{sec:lavagap}) and the GTA VI recorded run (\cref{sec:showcases}).

\paragraph{Paired LavaGap evaluation} We ran \nolinkurl{benchmarks/paired_play.py} on 2026-12-10 between 04:04 and 04:06 UTC. The model was \code{deepseek-chat} through the provider's API (one configured model, 12 s idle timeout, no retries, no context compaction). The game was \code{MiniGrid-LavaGapS7-v0}, with full observation and route candidates, a 35-step and 240-second budget, and one repeat per seed and arm. The run left a report, per-episode state with every native step, runtime traces, and the model sessions. We replayed each episode with Gymnasium and MiniGrid from its seed and its recorded actions. Agent positions, rewards, and terminations match at every step in all eight episodes. The box shows what each arm saw at the two decisions where the rule matched, what each chose, and the full action sequences.

\begin{snippetbox}[Paired LavaGap: observations, the injected experience, and decisions (subgoals translated from Chinese)]
\begin{lstlisting}[basicstyle=\ttfamily\scriptsize, breaklines=true, columns=fullflexible]
Seed 1000, decision 1. Observation fields shared by both arms (excerpt; JSON keys verbatim)
  "xy": [1, 1], "facing": "east", "front_tile": "~",
  "map_rows": ["#######", "#>~...#", "#.~...#", "#.....#", "#.~...#", "#.~..G#", "#######"]
  "actions": [
    {"id": "left",    "immediate_effect": {"facing_after": "north", "xy_after": [1, 1]}},
    {"id": "right",   "immediate_effect": {"facing_after": "south", "xy_after": [1, 1]}},
    {"id": "forward", "immediate_effect": {"tile_ahead": "~",
                                            "outcome": "episode ends in failure", "xy_after": [2, 1]}},
    ... pickup, drop, toggle, done ...,
    {"target": "stand on goal (5,5)", "primitive": "right",
     "description": "follow the current route to goal (5,5), 11 steps left, first do right"} ]

Added in the with-hint arm only
  "prior_experience": {"version": "lavagap-v1", "matches": [
      {"front_tile": "~", "action": "forward", "observed_outcome": "immediate_loss",
       "evidence": [{"episode": "holdout/lava24", "step": 2}, {"episode": "effects/lava24", "step": 6}],
       "counterexamples": 0}]}

Chosen action and saved subgoal (translated)
  baseline : right  "Follow the route to goal (5,5); first turn right to avoid the lava ahead."
  with hint: right  "Facing lava to the east; turn right to face south and go around on safe floor;
                     start the 11-step route to the goal at (5,5)."

Seed 1001, decision 3 (xy [3, 1], facing east, front tile lava; hint shown in the with-hint arm)
  baseline : right  "The tile ahead (4,1) is lava; turn right to face south and go down column 3
                     to avoid it."
  with hint: right  "Ahead (4,1) is lava; turn south to avoid the lava in row 1; follow the route,
                     first right."

Action sequences (identical in both arms)
  1000  right forward forward left forward forward forward forward right forward forward   (11, win)
  1001  forward forward right forward forward forward left forward forward right forward   (11, win)
  1003  forward forward forward forward right forward forward forward forward              ( 9, win)
  1004  forward forward forward forward right forward forward forward forward              ( 9, win)
\end{lstlisting}
\end{snippetbox}

\paragraph{GTA VI recorded run} \Cref{tab:gta6} lists the 15 recorded segments from our segment manifest. The manifest gives file name, size, and duration. GPT-6.2 Sol played all segments through an RSIGames-Play adapter (screenshots and game state in, scripted commands out), without human intervention, and a supervising program handled the relaunch. The adapter, logs, and recordings (45.71 GB) have not been publicly released yet.

\begin{table}[h]
\centering
\caption{\textbf{GTA VI recorded segments} (2026-12-07/08; from our segment manifest). ``Cum.'' = cumulative hours at the end of the segment.}
\label{tab:gta6}
\small
\begin{tabular}{@{}r l r r r@{}}
\toprule
\# & Segment file & Minutes & Cum.\ (h) & GB \\
\midrule
\tabinput{tables/gta6-segments.tex}
\bottomrule
\end{tabular}
\end{table}

\clearpage
\section{Additional Figures}
\label{app:figs}

\begin{figure}[h]
\centering
\includegraphics[width=\textwidth]{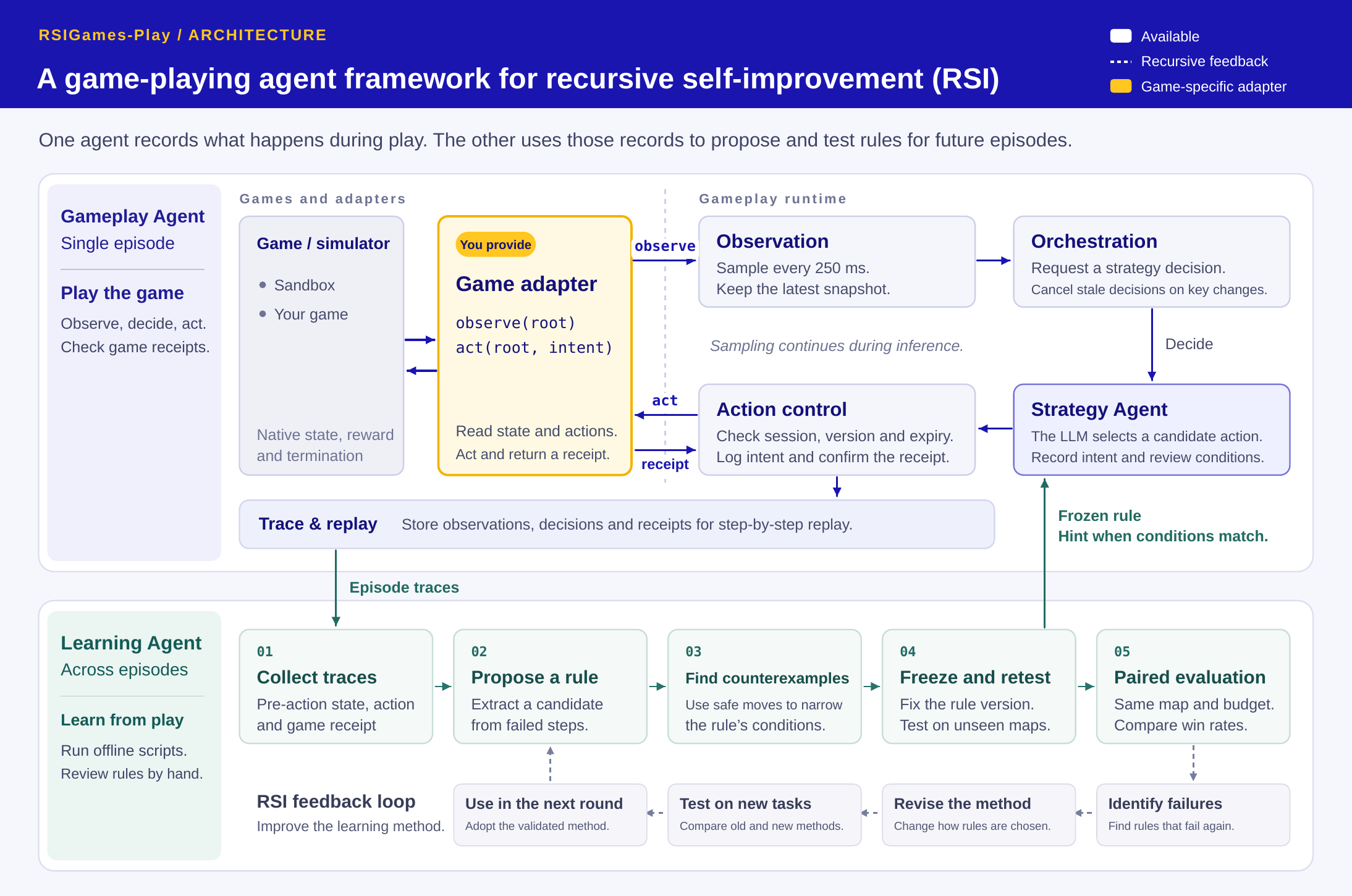}
\caption{\textbf{Alternative architecture view from the repository} (\nolinkurl{docs/media/architecture-en.svg}). A gameplay agent and a learning agent share game adapters. The gameplay runtime separates observation sampling, orchestration, strategy, and action control. The learning agent collects traces, proposes rules, finds counterexamples, freezes and retests, and runs paired evaluation, with a planned recursive feedback loop.}
\label{fig:supp-arch}
\end{figure}

\begin{figure}[h]
\centering
\includegraphics[width=\textwidth]{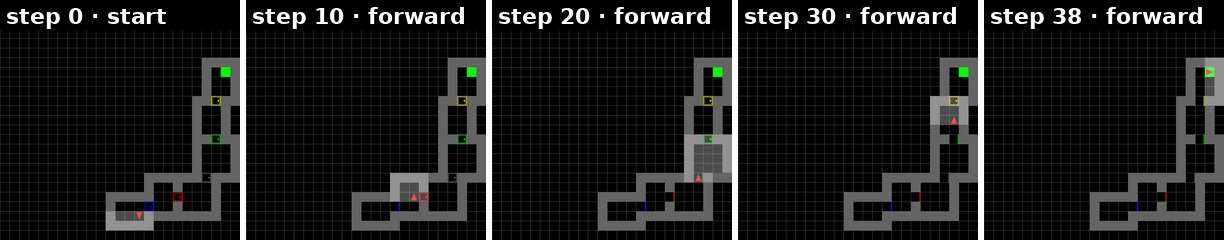}\\[4pt]
\includegraphics[width=\textwidth]{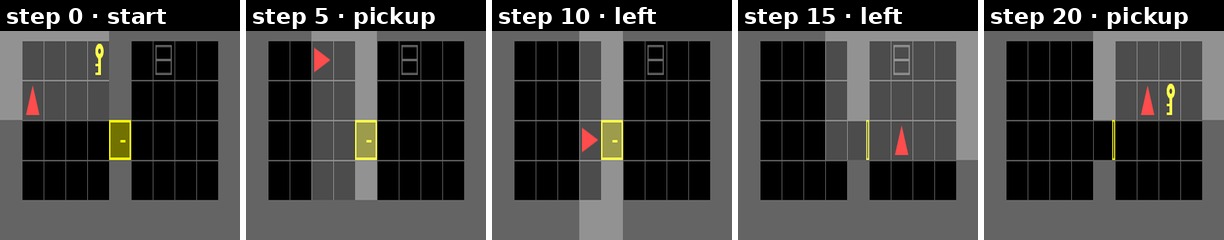}
\caption{\textbf{Two live-run episodes re-rendered from native replay.} Top: \nolinkurl{live-20261126/four-rooms-73} (MultiRoom N4-S5, 38 steps, win). Bottom: \nolinkurl{live-20261126/unlock-pickup-19} (UnlockPickup, 20 steps, win). Both were played by a model through the runtime on 2026-11-26, and the frames are re-rendered from the archived native actions.}
\label{fig:supp-replays}
\end{figure}
\clearpage
\section{Reproduction}
\label{app:repro}

\paragraph{Offline (R0/R1), no model key required}
\begin{lstlisting}[language=bash]
git clone https://github.com/Coolnextai/RSIGames-Play.git && cd RSIGames-Play
git checkout 100e0b99ece64b7daf2cd39513a0b04aa289bbc8
python3.12 -m venv .venv && .venv/bin/python -m pip install -r requirements.txt
.venv/bin/python benchmarks/replay.py          # -> Verified 62 episodes, 1050 native steps.
.venv/bin/python -m learning.lavagap --show-revision
(cd runtime && npm ci --ignore-scripts --no-audit --no-fund)
.venv/bin/python -m unittest discover -s tests -v   # 94 tests
node --test tests/test_*.mjs                        # 10 test files
# CAIRNFALL commitments (R0):
cd experiments/cairnfall/results/parity-v2
sha256sum freeze/freeze.json && cat freeze/freeze.sha256
sha256sum acceptance/protocol.md acceptance/round1-seeds.revealed.json
cat acceptance/protocol-lock.json
\end{lstlisting}

\paragraph{Environment used for this report} Linux; Python 3.13.18 in a virtual environment with the repository's requirements; Node.js 22.23.5 (the README asks for 24+; all Node tests passed on 22); NumPy 2.5.3, SciPy 1.18.1, Matplotlib 3.11.2 for analysis and figures. Our analysis scripts (\nolinkurl{analyze_cairnfall.py}, \nolinkurl{contract_probes.py}, \nolinkurl{render_replays.py}, \nolinkurl{render_lavagap_pair.py} for the paired LavaGap replay, \nolinkurl{analyze_supp.py} for the post-commit runs, and the figure and table generators) are released with this report. The tables in the paper are generated from their JSON outputs.

{\sloppy\paragraph{Live play (R2)} Requires Node.js 24+, runtime dependencies, and a model key (\code{DEEPSEEK\_API\_KEY} or a generic streaming chat-completions provider via \code{GAMEAGENT\_API\_KEY}, \code{GAMEAGENT\_MODEL\_URL}, \code{GAMEAGENT\_MODEL}). Run \texttt{run.py --adapter sandbox --fresh} and inspect observations, actions, and receipts with \texttt{monitor.py}. The CAIRNFALL experiment additionally needs macOS, Godot 4.7, an original CAIRNFALL checkout, and separate learner and GameAgent credentials. Per-game inputs, native frame records, and logs of parity-v2 are published as the release asset \texttt{cairnfall-parity-v2-data}; the game and its source are not in any published file.\par}

\paragraph{Licenses} Code: Apache-2.0. Dependency and third-party notices: \texttt{docs/licenses/} (Gymnasium, MiniGrid, pi coding-agent). Game media: \nolinkurl{docs/licenses/game-media.md}; cover art from the games' Steam store pages; recordings belong to their rights holders. The CAIRNFALL game is the project's own original work and is not redistributed.

\end{document}